\documentclass[letterpaper]{article}
\usepackage{aaai2027}
\usepackage[hyphens]{url}
\usepackage{graphicx}
\usepackage{natbib}
\usepackage{caption}
\usepackage{algorithm}
\usepackage{algorithmic}

\usepackage{newfloat}
\usepackage{listings}
\DeclareCaptionStyle{ruled}{labelfont=normalfont,labelsep=colon,strut=off}
\floatstyle{ruled}
\newfloat{listing}{tb}{lst}{}
\floatname{listing}{Listing}

\usepackage{booktabs}
\usepackage{amssymb}
\usepackage{mathtools}
\usepackage{amsmath}
\usepackage{amsthm}
\usepackage{multirow}
\usepackage{tabularx}
\title{A Structure-Aware Gradient Conflict Mitigation Framework for Parameter Sharing in Multi-Agent Reinforcement Learning}

\author {
    Qi Xiang\textsuperscript{\rm 1},
    Mingsheng Fu\textsuperscript{\rm 1,\rm 2}\corresponding,
    Liwei Huang\textsuperscript{\rm 1},
    Naizhuo Zeng\textsuperscript{\rm 1},
    Hong Qu\textsuperscript{\rm 1},
}
\affiliations {
    \textsuperscript{\rm 1}School of Computer Science and Engineering, University of Electronic Science and Technology of China, Chengdu, China\\
    \textsuperscript{\rm 2}School of Big Data and Information Engineering, Xinjiang University of Technology, Hotan, China\\
    xiangqi@std.uestc.edu.cn, fms@uestc.edu.cn
}

\DeclareCaptionLabelFormat{revisionnumber}{#1~#2}
\newsavebox{\ReviewGraphicBox}
\newlength{\ReviewGraphicRule}
\AtBeginDocument{\let\reviewgraphic\includegraphics}
\newcommand{\reviewgraphic}[2][]{\begingroup
  \sbox{\ReviewGraphicBox}{\includegraphics[#1]{#2}}\usebox{\ReviewGraphicBox}\llap{\smash{\color{red}\raisebox{-\dp\ReviewGraphicBox}{\vbox{\offinterlineskip
      \hrule height\ReviewGraphicRule
      \hbox to \wd\ReviewGraphicBox{\vrule width\ReviewGraphicRule
               height\dimexpr\ht\ReviewGraphicBox+\dp\ReviewGraphicBox-2\ReviewGraphicRule\relax
               depth0pt\hfil\vrule width\ReviewGraphicRule}\hrule height\ReviewGraphicRule
    }}}}\endgroup}

\begin{document}

\maketitle

\begin{abstract}
Parameter sharing (PS) is widely used in multi-agent reinforcement learning (MARL). However, PS couples different agent-wise optimization processes by forcing heterogeneous gradients to update the same parameters, which can induce conflicting optimization interference and suboptimal learning. In this paper, we analyze gradient conflicts in MARL and reveal key structural patterns: conflicts are localized across layers and tensors, conflict-prone regions dynamically change during training, and full-network aggregation can obscure fine-grained interference. Motivated by these observations, we propose \textit{AL-GCM-MARL}, a general structure-aware gradient conflict mitigation framework that exploits conflict structures through adaptive layer localization and tensor-level conflict resolution. The framework is compatible with different conflict resolution operators, and applicable to both value-decomposition and policy-gradient MARL methods. Extensive experiments demonstrate that AL-GCM-MARL consistently improves cooperative performance across diverse MARL backbones, while preserving PS parameter efficiency without additional agent-specific parameters.
\end{abstract}

\begin{links}
    \link{Code}{https://github.com/XiangqiUESTC/AL-GCM-MARL}
\end{links}

\section{Introduction}
Multi-agent reinforcement learning (MARL)~\cite{hernandez2019survey} has achieved great success in domains such as robotic coordination~\cite{mnih2015human} and games~\cite{naturestarcraft}. A widely adopted paradigm in MARL is centralized training with decentralized execution (CTDE)~\cite{sunehag2018value}, where agents are trained in a centralized way with access to global information and execute actions based on their local observations in a decentralized way. Under CTDE, MARL methods are typically categorized into value-decomposition (VD) and policy-gradient (PG) approaches~\cite{rashid2018qmix,Yu2022mappo}.

In both VD and PG MARL, agent behaviors are modeled by individual agent networks. Ideally, each agent should have its own network to better capture agent-specific characteristics and enable specialized strategies. However, independent networks incur substantial parameter overhead and training costs as the number of agents grows~\cite{kim2023parameter,bettini2023heterogeneous,chu2017parameter}, while potentially suffering from inefficient learning of cooperative policies due to isolated optimization~\cite{terry2020revisiting}.

To overcome the limitations of independent parameterization, MARL methods widely adopt parameter sharing (PS), where agents share the same agent network parameters~\cite{gupta2017cooperative}. PS reduces parameter redundancy and improves sample efficiency by allowing agents to learn from shared experiences~\cite{christianos2021scaling}. However, PS also couples heterogeneous agent-wise optimization processes by forcing different learning signals to update the same parameters. Such coupling can induce gradient conflicts, where updates beneficial for some agents may interfere with others. Our empirical analysis shows that these conflicts are not only inherent to shared optimization but also prevalent in practical MARL training.

To alleviate the interference induced by PS, existing MARL methods mainly introduce agent-specific components or adaptive sharing mechanisms that modify the sharing structure among agents. Representative approaches, including selective parameter sharing~\cite{christianos2021scaling}, gradient-guided neuron cloning~\cite{pmlr-v267-qin25c}, adaptive masking~\cite{li2024kaleidoscope}, heterogeneous dynamic parameter sharing~\cite{hetdps}, and hypernetwork-based parameter generation~\cite{hypermarl}, allow different agents to access different subsets or structures of parameters. However, these approaches alleviate interference by modifying the parameterization structure, which introduces a trade-off between agent specialization and the parameter efficiency of PS. We study whether the optimizer can address inter-agent conflict while preserving the shared architecture.

Beyond modifying parameterization structures, gradient conflict mitigation methods provide another perspective by directly modifying conflicting update directions, such as PCGrad~\cite{yu2020gradient} and ConFIG~\cite{liu2024config}. However, existing methods typically operate on full-network gradients, without considering that agent-wise conflicts may exhibit structured and non-uniform distributions across network components. This design is suitable for conventional multi-task learning~\cite{ChenNHLKCA20}, but is less aligned with PS-based MARL, where shared agent networks may contain localized and dynamic conflict patterns. Our empirical analysis reveals four structural patterns of MARL gradients: 1) conflicts are localized across layers, 2) conflict structures dynamically evolve during training, 3) tensor-level gradients exhibit significant scale imbalance, and 4) full-network aggregation can obscure fine-grained interference. These observations indicate that global conflict resolution is insufficient and motivate a structure-aware conflict mitigation framework.

Motivated by these observations, we propose \textbf{AL-GCM-MARL}, a general structure-aware gradient conflict mitigation framework for MARL. AL-GCM-MARL exploits structural patterns of gradient conflicts through adaptive conflict localization across layers and tensor-level conflict resolution. Unlike parameterization-based approaches that introduce agent-specific parameters or modify the sharing structure, AL-GCM-MARL preserves the PS architecture and directly mitigates inter-agent gradient conflicts within the shared parameter space. Moreover, the framework is compatible with different conflict resolution operators, and can be applied to both VD and PG MARL methods.

We evaluate the proposed framework on SMAC~\cite{samvelyan2019starcraft} and Predator-Prey~\cite{boehmer2020dcg}. Extensive experiments with different conflict resolution operators and MARL backbones validate the generality of AL-GCM-MARL. Specifically, under QMIX~\cite{rashid2018qmix} and MAPPO~\cite{Yu2022mappo}, the PCGrad instantiation of AL-GCM-MARL improves the average final test win rate over the strongest PS baselines by up to \textbf{29.2\%} and \textbf{59.6\%}, respectively. Moreover, AL-GCM-MARL preserves PS parameter efficiency and introduces modest training overhead. The main contributions of this work are summarized as follows.

\begin{itemize}
    \item We reveal that gradient conflicts in PS-MARL exhibit localized and dynamic structures across layers and tensors, highlighting the limitation of global conflict resolution.

    \item We propose AL-GCM-MARL, a general structure-aware framework that exploits conflict structures through adaptive layer localization and tensor-level mitigation while preserving the PS architecture.

    \item We demonstrate AL-GCM-MARL's effectiveness and generality across conflict resolution operators and MARL paradigms, with performance gains and PS efficiency.
\end{itemize}

\section{Related Work}

\paragraph{Cooperative MARL.}
Cooperative MARL methods mainly follow the CTDE paradigm and can be categorized into VD-based and PG-based approaches. VD-based MARL methods, such as VDN~\cite{sunehag2018value}, QMIX~\cite{rashid2018qmix}, QTRAN~\cite{son2019qtran}, and QPLEX~\cite{wang2021qplex}, factorize the joint value function into individual utilities. PG-based MARL methods directly optimize decentralized policies, with MAPPO~\cite{Yu2022mappo} being a widely adopted baseline.

\paragraph{Parameter Sharing.}
Parameter sharing (PS) is widely adopted in MARL to improve scalability and sample efficiency by enabling agents to learn from shared experiences. However, sharing parameters may restrict the ability of agents to specialize in different roles. To address this limitation, existing methods improve specialization within shared networks through agent identifiers~\cite{terry2020revisiting}, learned roles~\cite{wang2020roma}, or mutual information-based diversity objectives~\cite{cdsmarl2021}. Greater flexibility is achieved through group-level sharing, including cluster-specific networks~\cite{christianos2021scaling}, subnetworks~\cite{aps2024}, and adaptive grouping~\cite{hetdps}. Finer-grained approaches enable agent-specific parameterization through structured pruning~\cite{kim2023parameter}, learned masks~\cite{li2024kaleidoscope}, or hypernetworks~\cite{hypermarl}. More recently, GradPS~\cite{pmlr-v267-qin25c} and HPS~\cite{fu2026hps} leverage inter-agent gradient conflicts to guide parameter-sharing decisions. Recon~\cite{shi2023recon} identifies high-conflict layers and makes them task-specific. In contrast, AL-GCM-MARL preserves the shared network architecture and directly mitigates gradient conflicts through adaptive layer selection and tensor-level correction. More details can be found in Appendix~\ref{app:extended-related-work}.

\section{Preliminaries}

\paragraph{Dec-POMDP.}
We formulate the cooperative MARL problem as a Decentralized Partially Observable Markov Decision Process (Dec-POMDP), defined by a tuple $<\mathcal{S}, \mathcal{A}, \mathcal{P}, r, \mathcal{O}, \gamma>$. At each timestep, agent $k \in \{1,\ldots,K\}$ selects an action $a_k \in \mathcal{A}$ based on its action-observation history $\tau_k \in (\mathcal{O}\times\mathcal{A})^*$, forming a joint action $\mathbf{a}\in\mathcal{A}^K$ that induces the transition $s' \sim \mathcal{P}(s'|s,\mathbf{a})$. All agents share the same team reward $r(s,\mathbf{a})$, and the goal is to learn a joint policy that maximizes the team return.

\paragraph{VD MARL.}
In VD MARL, the centralized joint action-value function $Q_{\mathrm{tot}}(\boldsymbol{\tau}, \mathbf{a})$ is factorized into a set of agent utility functions $[Q_k(\tau_k,a_k)]_{k=1}^K$ under CTDE:
\begin{equation}\label{eq:vd}
Q_{\mathrm{tot}}(\boldsymbol{\tau}, \mathbf{a}) = f_{\mathrm{mix}}\!\big(Q_1(\tau_1,a_1), \dots, Q_K(\tau_K,a_K)\mid s\big),
\end{equation}
 where $f_{\mathrm{mix}}$ is the mixing function. The parameters $\boldsymbol{\theta}$ are optimized by minimizing the temporal-difference (TD) loss.
\begin{equation}\label{eq:td_obj}
\mathcal{L}_{\mathrm{V}}(\boldsymbol{\theta}) =
\mathbb{E}_{(\boldsymbol{\tau},\mathbf{a},r,\boldsymbol{\tau}')\in\mathcal{D}} \left[\big(y - Q_{\mathrm{tot}}(\boldsymbol{\tau},\mathbf{a};\boldsymbol{\theta})\big)^2 \right],
\end{equation}
where $ y = r + \gamma \max_{\mathbf{a}'} Q_{\mathrm{tot}}(\boldsymbol{\tau}', \mathbf{a}')$ denotes the TD target.

\paragraph{PG MARL.}
In PG MARL, each agent follows a decentralized policy $\pi_k(a_k|\tau_k)$ and is trained with the help of a centralized critic. The actor parameters $\boldsymbol{\theta}$ are optimized by a policy objective of the form
\begin{equation}\label{eq:pg_obj}
\mathcal{L}_{\mathrm{P}}(\boldsymbol{\theta}) = -\mathbb{E}_{(\boldsymbol{\tau},\mathbf{a})} \left[
\sum_{k=1}^{K} \log \pi_k(a_k|\tau_k;\boldsymbol{\theta}) \, A(\boldsymbol{\tau},\mathbf{a}) \right],
\end{equation}
where $A(\boldsymbol{\tau},\mathbf{a})$ denotes the joint advantage estimate.

\section{Gradient Conflicts in MARL Optimization}
In MARL, PS couples agent-wise optimization through shared agent networks. We analyze this coupling from an agent-wise gradient perspective and compare the optimization behaviors under unshared and shared parameterizations.

\begin{figure}[t]
\centering
\includegraphics[scale=0.6]{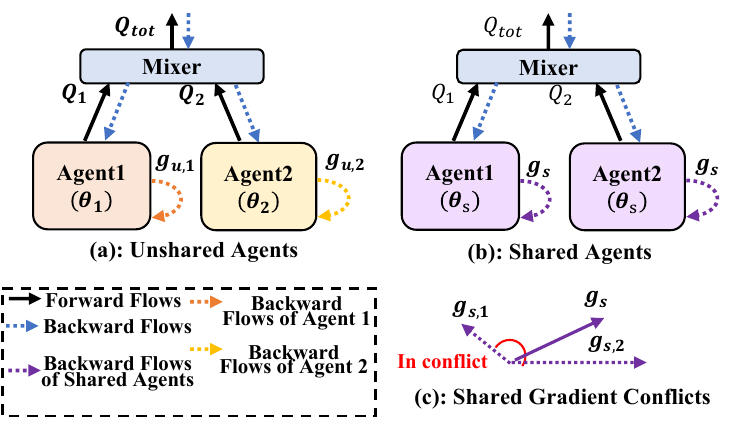}
\caption{Gradient conflict in MARL. Misaligned agent gradients can cause the shared update $g_s$ to deviate from individual optimization directions.}
\label{fig:gradient_conflict}
\end{figure}

\begin{figure}[t]
    \centering
    \includegraphics[scale=0.2]{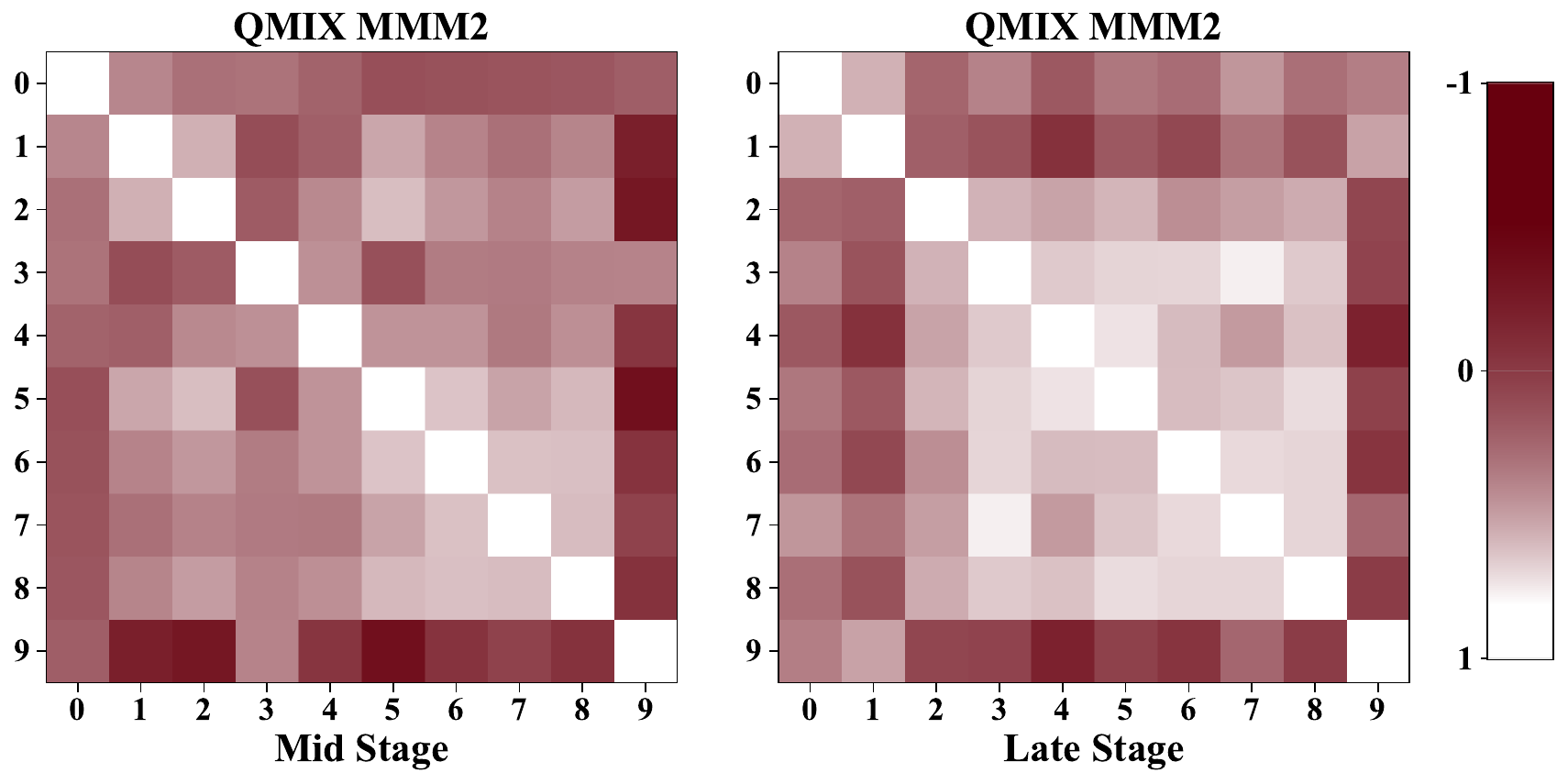}
    \caption{Pairwise cosine similarity between agent-wise gradients $\{g_{s,k}\}$ of QMIX with PS under \textit{MMM2} during middle and late training stages. Deeper colors indicate stronger gradient conflicts between agents.}
    \label{fig:mmm2_conflict}
\end{figure}

\begin{figure}[t]
    \centering
    \includegraphics[scale=0.19]{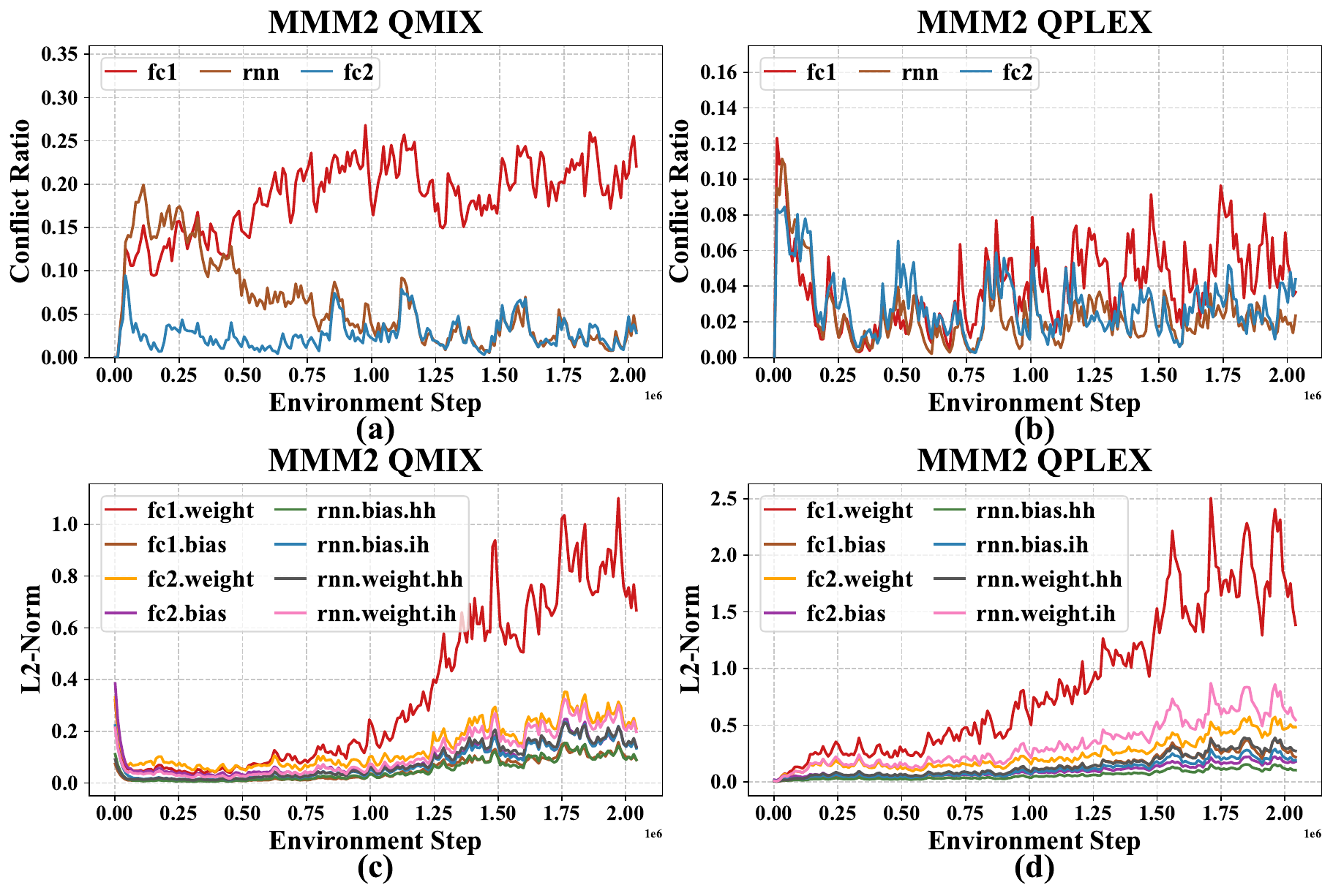}
    \caption{(a)-(b) Layer-wise conflict ratios in QMIX, and QPLEX  under \textit{MMM2}.
    (c)-(d) Gradient norms of parameter tensors across layers in QMIX and QPLEX under \textit{MMM2}.
    }
    \label{fig:layer_conflict}
\end{figure}

\begin{figure}[t]
    \centering
    \includegraphics[scale=0.19]{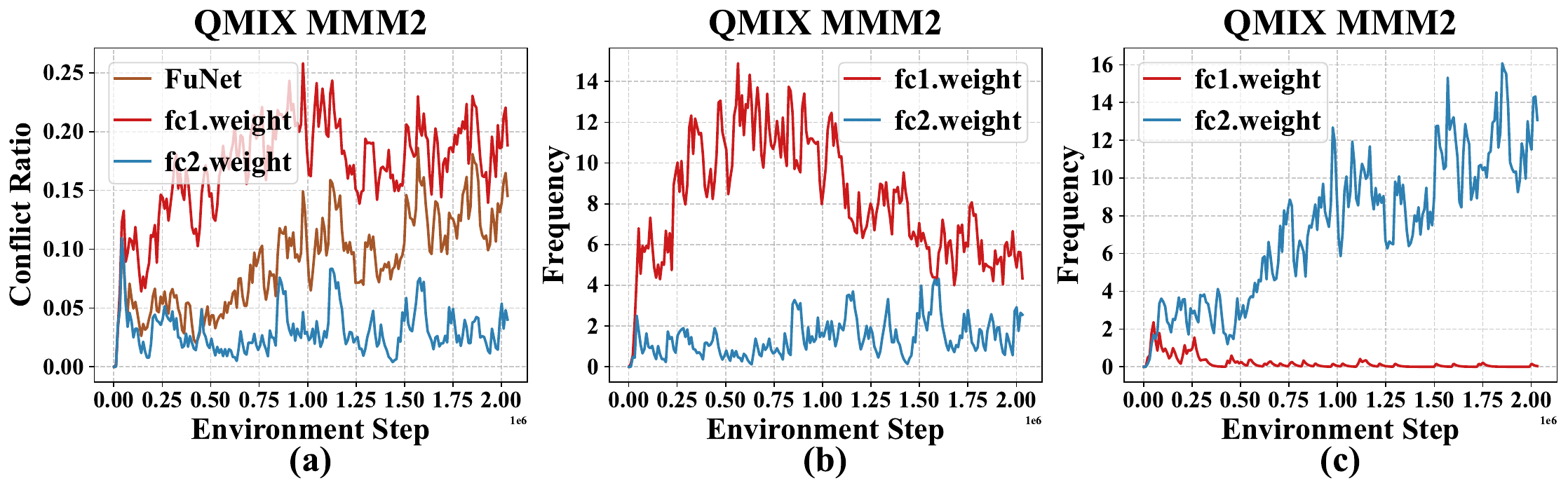}
\caption{Conflict analysis at the full network and tensor levels. (a) Conflict ratio (CR) on \texttt{fc1}, \texttt{fc2}, and the full network. (b) Frequency of instances where a layer exhibits conflict while the full network does not. (c) Frequency of instances where the full network exhibits conflict while individual layers do not.}
    \label{fig:component_vs_full}
\end{figure}

\paragraph{Unified Agent-wise Gradient Contribution View.}
The optimization of both VD and PG MARL can be characterized through a unified agent-wise gradient contribution view. Agent networks can be parameterized either independently or through PS. In the unshared setting, each agent $k$ maintains its own parameters $\boldsymbol{\theta}_k$, while in the shared setting, all agents optimize a common parameter set $\boldsymbol{\theta}_s$.

We denote the gradient contribution induced through agent $k$ as $\tilde{g}_k(\boldsymbol{\theta})$, which represents its contribution to the overall optimization gradient:
\begin{equation}\label{eq:local_grad_unified}
\tilde{g}_k(\boldsymbol{\theta}) = \nabla_{\boldsymbol{\theta}}\mathcal{L}^{(k)},
\end{equation}
where $\mathcal{L}^{(k)}$ denotes the corresponding gradient decomposition term rather than an independent agent-specific objective.

For VD MARL, e.g., QMIX, the gradient contribution is
\begin{equation}\label{eq:local_grad_vd}
\tilde{g}_{k,\mathrm{V}}(\boldsymbol{\theta}) = -2\,\mathrm{TD}
\cdot \frac{\partial f_{\mathrm{mix}}}{\partial Q_k}
\nabla_{\boldsymbol{\theta}}Q_k ,
\end{equation}
where $\mathrm{TD}=y-Q_{\mathrm{tot}}$ denotes the TD error.

For PG MARL, the policy-gradient contribution is
\begin{equation}\label{eq:local_grad_pg}
\tilde{g}_{k,\mathrm{P}}(\boldsymbol{\theta}) = -A(\boldsymbol{\tau},\mathbf{a}) \nabla_{\boldsymbol{\theta}}
\log \pi_k(a_k|\tau_k).
\end{equation}

Accordingly, the unshared update is
\begin{equation}\label{eq:unified_unshared_grad}
g_{u,k} = \tilde{g}_k(\boldsymbol{\theta}_k),
\end{equation}
while under PS, agent-wise contributions are induced on the shared parameters:
\begin{equation}\label{eq:unified_shared_local_grad}
g_{s,k} = \tilde{g}_k(\boldsymbol{\theta}_s),
\end{equation}
and aggregated as
\begin{equation}\label{eq:unified_shared_grad}
g_s = \sum_{k=1}^{K}g_{s,k}.
\end{equation}

\begin{figure*}[t]
    \centering
    \includegraphics[scale=0.63]{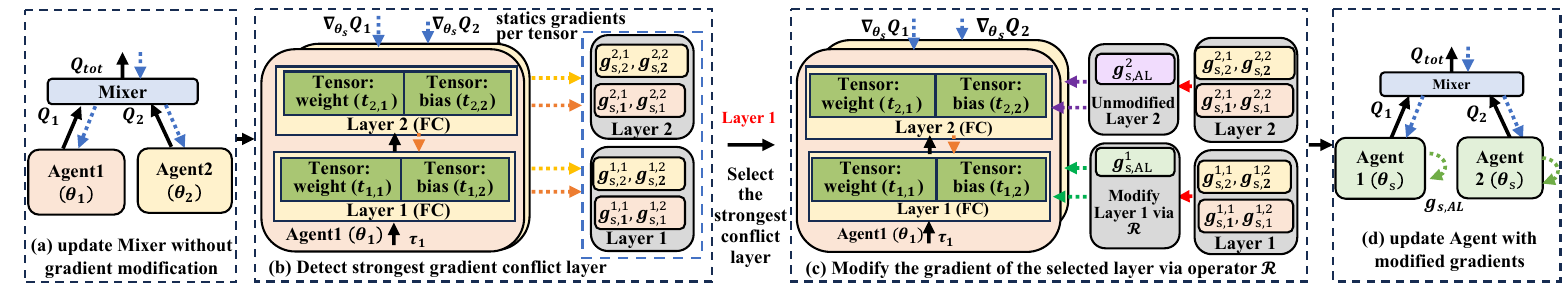}
\caption{Overview of AL-GCM-MARL. (a) Update mixer without modification. (b)-(c) Core steps of AL-GCM-MARL, identify the most conflict-prone layer and apply AL-GCM-MARL at the tensor level. (d) Update agents with modified gradients.}
    \label{fig:alpcgrad_flow}
\end{figure*}

\paragraph{Absence of Gradient Interference under Unshared Parameters.}
As shown in Fig. \ref{fig:gradient_conflict}(a), each agent maintains its own parameter set $\{\boldsymbol{\theta}_k\}_{k=1}^{K}$ and is independently updated by $g_{u,k}$. Although gradients from different agents may be misaligned, they act on disjoint parameter spaces and are never combined into a shared update. Thus, gradient misalignment does not cause interference during parameter optimization.

\paragraph{Gradient Conflict under Shared Parameters.}
Under PS, as shown in Fig. \ref{fig:gradient_conflict}(c), agent-wise gradients are aggregated on the shared parameter space $\boldsymbol{\theta}_s$ according to \eqref{eq:unified_shared_grad}. When two agent-wise gradients satisfy
\[
\langle g_{s,k},g_{s,j}\rangle<0,
\]
where $\langle\cdot,\cdot\rangle$ denotes the inner product, their optimization signals have conflicting directions. Such conflicts may cause the aggregated update $g_s$ to deviate from individual agent-wise directions, leading to potential optimization interference.

To verify the existence of such conflicts in practical MARL training, we analyze the pairwise cosine similarities between agent-wise gradients in QMIX under the \textit{MMM2} scenario at middle and late training stages. As shown in Fig.~\ref{fig:mmm2_conflict}, substantial inter-agent conflicts persist throughout training, indicating that gradient misalignment is a persistent characteristic of PS-based MARL optimization.

\section{Method}

\subsection{Global Gradient Conflict Resolution}
\label{sec:global_conflict_resolution}
A straightforward approach to mitigate gradient conflicts under PS is to apply existing conflict resolution operators, such as PCGrad~\cite{yu2020gradient} and ConFIG~\cite{liu2024config}, to the full shared-network gradients. Specifically, the conflict-resolved shared update is obtained as
\begin{equation}
g_{s,\mathcal{R}} = \mathcal{R}(\{g_{s,k}\}_{k=1}^{K};\boldsymbol{\theta}_s),
\end{equation}
where $\mathcal{R}(\cdot)$ denotes the conflict resolution operator and $g_{s,\mathcal{R}}$ replaces the original shared update $g_s$ in \eqref{eq:unified_shared_grad}.

However, such global resolution overlooks the structured conflict patterns across network components in MARL. We next analyze these patterns and introduce a structure-aware gradient conflict mitigation framework.

\subsection{Structural Patterns of Gradient Conflicts in MARL}
\label{sec:empirical_conflicts}
We empirically analyze gradient conflicts in shared agent networks and identify the following structural patterns.

\textbf{Conflicts exhibit layer-wise localization.}
We measure layer-wise conflict ratios as the fraction of agent pairs with negative cosine similarity. As shown in Figs.~\ref{fig:layer_conflict}(a)-(b), conflicts are unevenly distributed across layers, with certain layers (e.g., \textit{fc1} in QMIX) consistently exhibiting higher conflict, indicating localized inter-agent interference. Note that the agent network in QMIX and QPLEX is DRQN, where a GRU layer is preceded and followed by FC layers.

\textbf{Conflict localization dynamically changes during training.}
Figs.~\ref{fig:layer_conflict}(a)-(b) also show that the most conflict-prone layer varies throughout training. Although \textit{fc1} dominates in QMIX after 0.25M steps, QPLEX exhibits shifting conflict concentrations across layers, indicating that conflict structures are dynamic and require adaptive localization.

\textbf{Tensor-level gradients exhibit significant scale imbalance.}
As shown in Figs.~\ref{fig:layer_conflict}(c)-(d), gradient magnitudes vary across parameter tensors. Dominant tensors, such as \textit{fc1.weight}, can overwhelm other conflict signals during joint correction, motivating tensor-level conflict resolution.

\textbf{Full-network aggregation may obscure fine-grained conflicts.}
Fig.~\ref{fig:component_vs_full} compares the conflict signals at the full-network and tensor levels. Conflicts may arise in individual tensors (e.g., \textit{fc1.weight}) without being reflected at the full-network level, or vice versa, indicating that global conflict resolution may misrepresent local conflict patterns.

These observations motivate three key design principles: adaptive conflict localization, tensor-level conflict resolution, and structure-matched mitigation granularity. Further empirical results are presented in Appendix~\ref{app:structural-patterns}.

\subsection{AL-GCM-MARL: Structure-Aware Gradient Conflict Mitigation}
\label{sec:al_framework}
To address the above limitations, we propose \textit{AL-GCM-MARL}, a structure-aware gradient conflict mitigation framework for MARL. Instead of applying a conflict resolution operator globally over all parameters, AL-GCM-MARL exploits the structural patterns of gradient conflicts by first localizing conflicts to the most conflict-prone layer and then applying the operator at the tensor level. Unlike existing conflict resolution methods that treat the shared network as a unified optimization space, AL-GCM-MARL adapts the mitigation granularity to the observed conflict structures.

Formally, given a conflict resolution operator $\mathcal{R}$, the proposed update is defined as
\begin{equation}
g_{s,AL} = \mathcal{F}_{AL}(\{g_{s,k}\}_{k=1}^{K};
\mathcal{R},\boldsymbol{\theta}_s),
\end{equation}
where $\mathcal{F}_{AL}$ denotes the structure-aware conflict mitigation process, including adaptive layer localization and tensor-level application of $\mathcal{R}$ with agent-wise gradients $\{g_{s,k}\}_{k=1}^{K}$ in the shared parameter space $\boldsymbol{\theta}_s$.

This framework is compatible with different conflict resolution operators. As shown in Fig. \ref{fig:alpcgrad_flow}, the detailed procedure consists of two main steps.

\textbf{Adaptive conflict localization.}
To identify where inter-agent conflicts are most frequent, AL-GCM-MARL analyzes the shared local gradients layer by layer. For each layer $l\in\{1,\dots,L\}$, let $T_l$ denote its set of parameter tensors (e.g., \textit{fc1.weight}, \textit{fc1.bias}), and let $\boldsymbol{\theta}_{s}^{l,t}$ denote the parameters corresponding to tensor $t$ in layer $l$. The gradient induced by agent $k$ on $\boldsymbol{\theta}_{s}^{l,t}$ is denoted as $g_{s,k}^{l,t}$.

We define the layer-wise conflict ratio $\mathrm{CR}(l)$ as
\begin{equation}\label{eq:conflict_ratio}
\resizebox{0.95\linewidth}{!}{$
\mathrm{CR}(l) = \frac{2}{K(K-1)|T_l|} \sum_{k<j} \sum_{t\in T_l}
\mathbb{I}\Big( \langle g_{s,k}^{l,t},g_{s,j}^{l,t}\rangle <0 \Big).
$}
\end{equation}
where $\mathbb{I}(\cdot)$ is the indicator function. This metric measures the proportion of agent pairs exhibiting conflicting gradients across all tensors within layer $l$.

Computing conflicts at the tensor level avoids domination by individual high-magnitude tensors (e.g., \textit{fc1.weight} in Figs.~\ref{fig:layer_conflict}(c)-(d)) and reveals conflicts in low-magnitude tensors (e.g., \textit{fc1.bias}), providing a more reliable estimate of intra-layer conflict.

The most conflict-prone layer is selected by
\begin{equation}
l^* = \arg\max_l \ \mathrm{CR}(l).
\end{equation}

Selecting the conflict-prone layer enables AL-GCM-MARL to capture the localized and dynamic conflict structures observed in Figs.~\ref{fig:layer_conflict}(a)-(b), while addressing the mismatch between full-network and tensor-level conflict signals shown in Fig.~\ref{fig:component_vs_full}.

\textbf{Tensor-level conflict resolution.}
After identifying the most conflict-prone layer $l^*$, AL-GCM-MARL applies the selected operator $\mathcal{R}$ independently to each tensor within that layer. This tensor-level resolution preserves fine-grained conflict information and avoids masking conflicts caused by gradient scale imbalance across tensors.

Specifically, for each tensor $t\in T_{l^*}$, the corrected tensor update is obtained as
\begin{equation}
g_{s,AL}^{l^*,t} = \mathcal{R}
\big( \{g_{s,k}^{l^*,t}\}_{k=1}^{K}; \boldsymbol{\theta}_{s}^{l^*,t}
\big).
\end{equation}

The corrected update for layer $l^*$ is then formed by concatenating all tensor-wise outputs:
\begin{equation}
g_{s,AL}^{l^*} = \texttt{Concat}
\big( \{g_{s,AL}^{l^*,t}\}_{t\in T_{l^*}}
\big).
\end{equation}

For all other layers $l\neq l^*$, AL-GCM-MARL retains the standard aggregated gradient:
\begin{equation}
g_{s,AL}^{l} = \sum_{k=1}^{K}g_{s,k}^{l},
\end{equation}
where $g_{s,k}^{l} = \texttt{Concat} ( \{g_{s,k}^{l,t}\}_{t\in T_l})$.

The complete shared update is assembled as
\begin{equation}
g_{s,AL} = \texttt{Concat} ( g_{s,AL}^{1}, \dots, g_{s,AL}^{l^*},
\dots, g_{s,AL}^{L} ).
\end{equation}

The overall procedure of AL-GCM-MARL is summarized in Algorithm~\ref{alg:algcm}. Note that AL-GCM-MARL modifies only shared agent networks, i.e., utility networks for VD and actors for PG, while keeping mixers and critics unchanged.

\begin{algorithm}[t]
\caption{AL-GCM-MARL}
\label{alg:algcm}
\begin{algorithmic}[1]
\REQUIRE Agent-wise gradients $\{g_{s,k}\}_{k=1}^{K}$, conflict resolution operator $\mathcal{R}$
\ENSURE Conflict-mitigated gradient $g_{s,AL}$
\STATE Compute layer-wise conflict ratios $\{\mathrm{CR}(l)\}_{l=1}^{L}$
\STATE Select the most conflict-prone layer:
$l^*=\arg\max_l \mathrm{CR}(l)$
\FOR{each tensor $t\in T_{l^*}$}
    \STATE Apply $\mathcal{R}$ to tensor gradients $\{g_{s,k}^{l^*,t}\}_{k=1}^{K}$
\ENDFOR
\STATE Concatenate corrected tensor updates to obtain $g_{s,AL}^{l^*}$
\FOR{each layer $l\neq l^*$}
    \STATE Retain the original gradient update
\ENDFOR
\STATE Concatenate all layer updates to obtain $g_{s,AL}$
\RETURN $g_{s,AL}$
\end{algorithmic}
\end{algorithm}

\section{Experiments}

\subsection{Experimental Settings}

\textbf{Framework Instantiations.}
The proposed \textbf{AL-GCM-MARL} framework supports various conflict resolution operators. We adopt \textit{PCGrad}~\cite{yu2020gradient} as the default instantiation, termed \textbf{AL-PCGrad}, given its representative design and widespread use. To assess the framework's generality, we further instantiate it with \textit{ConFIG}~\cite{liu2024config}, \textit{CAGrad}~\cite{cagrad}, \textit{FAMO}~\cite{famo}, and \textit{GCond}~\cite{gcond}.

\textbf{MARL Backbones.}
We evaluate AL-PCGrad on three representative MARL backbones: \textit{QMIX} and \textit{QPLEX} for VD-based MARL, and \textit{MAPPO} for PG-based MARL.

\textbf{Environments.}
We evaluate the proposed framework on two MARL benchmarks: \textit{SMAC}~\cite{samvelyan2019starcraft} and \textit{Predator-Prey} (PP)~\cite{boehmer2020dcg}. For SMAC, we select six representative maps (\textit{MMM2}, \textit{MMM3}, \textit{MMM4}, \textit{3s5z\_vs\_3s6z}, \textit{5m\_vs\_6m}, and \textit{27m\_vs\_30m}), along with two PP variants (\textit{small}, \textit{large}). These scenarios present diverse coordination challenges, including numerical disadvantage (\textit{5m\_vs\_6m}, \textit{3s5z\_vs\_3s6z}), agent heterogeneity (\textit{MMM2--4}), and large-scale unit control (\textit{27m\_vs\_30m}), potentially intensifying gradient conflicts under PS. SMAC serves as the primary evaluation benchmark.

\textbf{Baselines.}
We compare the proposed framework with representative recent state-of-the-art PS methods for MARL, including \textit{FuPS}~\cite{samvelyan2019starcraft}, \textit{FuPS+ID}~\cite{samvelyan2019starcraft}, \textit{SePS}~\cite{christianos2021scaling}, \textit{Kaleidoscope}~\cite{li2024kaleidoscope}, \textit{GradPS}~\cite{pmlr-v267-qin25c}, \textit{HyperMARL}~\cite{hypermarl}, and \textit{HetDPS}~\cite{hetdps}. We also include \textit{NoPS} as a non-sharing baseline. Specifically, FuPS+ID is used as the default PS strategy for QMIX, QPLEX, and MAPPO.

\textbf{Implementation and Evaluation Details.}
All PS baselines, MARL backbones, and the conflict resolution operators are implemented based on their publicly available source code. Training follows the standard benchmark settings, with five independent runs per experiment. We report mean test win rates on SMAC and mean test returns on PP. All experiments are conducted using NVIDIA RTX 4090 GPUs. Detailed hyperparameters and experimental configurations are provided in Appendix~\ref{app:evaluation-protocols}.

\begin{figure}[t]
\centering
\reviewgraphic[scale=0.16]{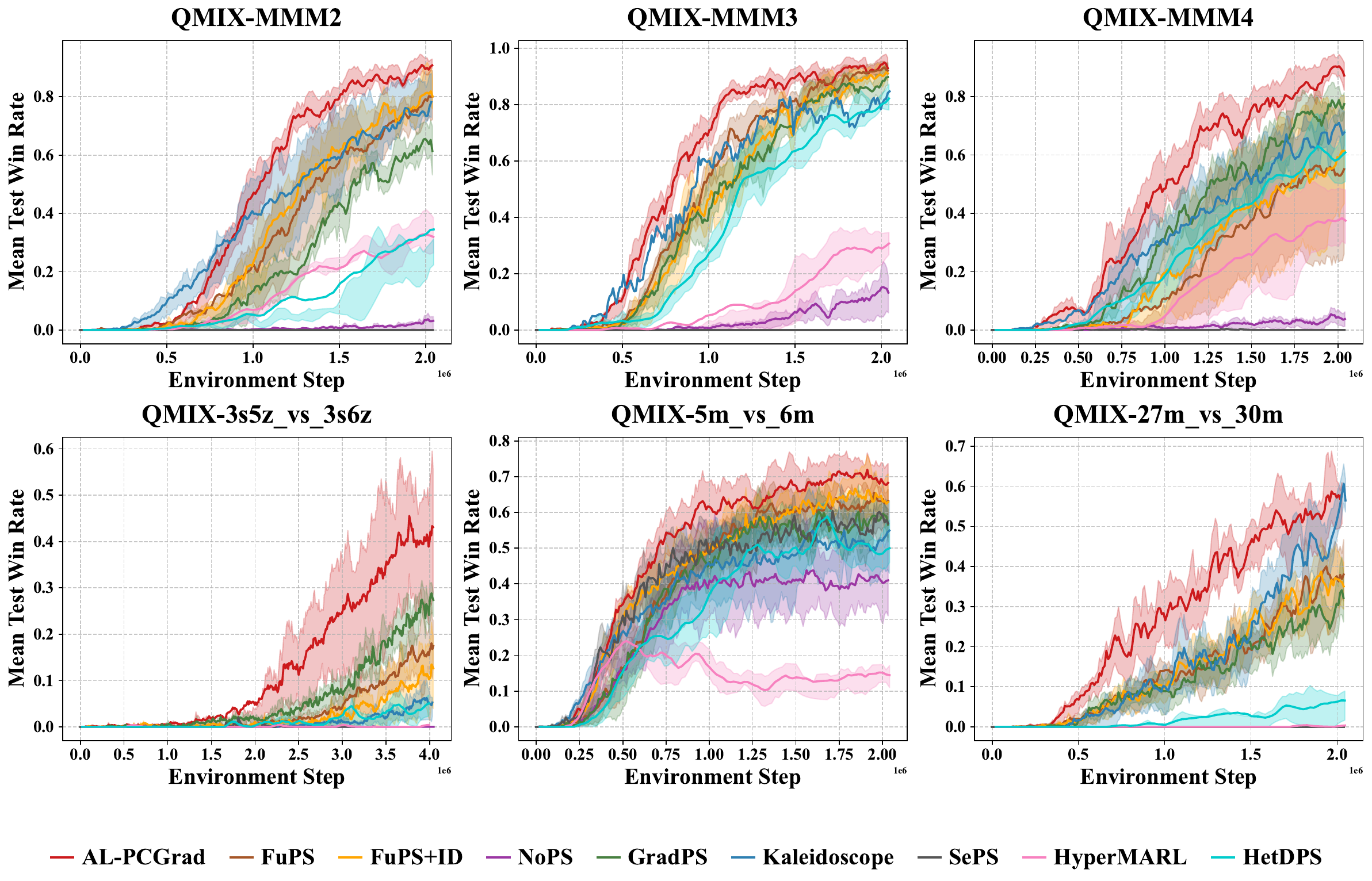}
\caption{Results of PS methods with QMIX in SMAC.}
\label{fig:qmix_main}
\end{figure}

\begin{figure}[t]
\centering
\reviewgraphic[scale=0.16]{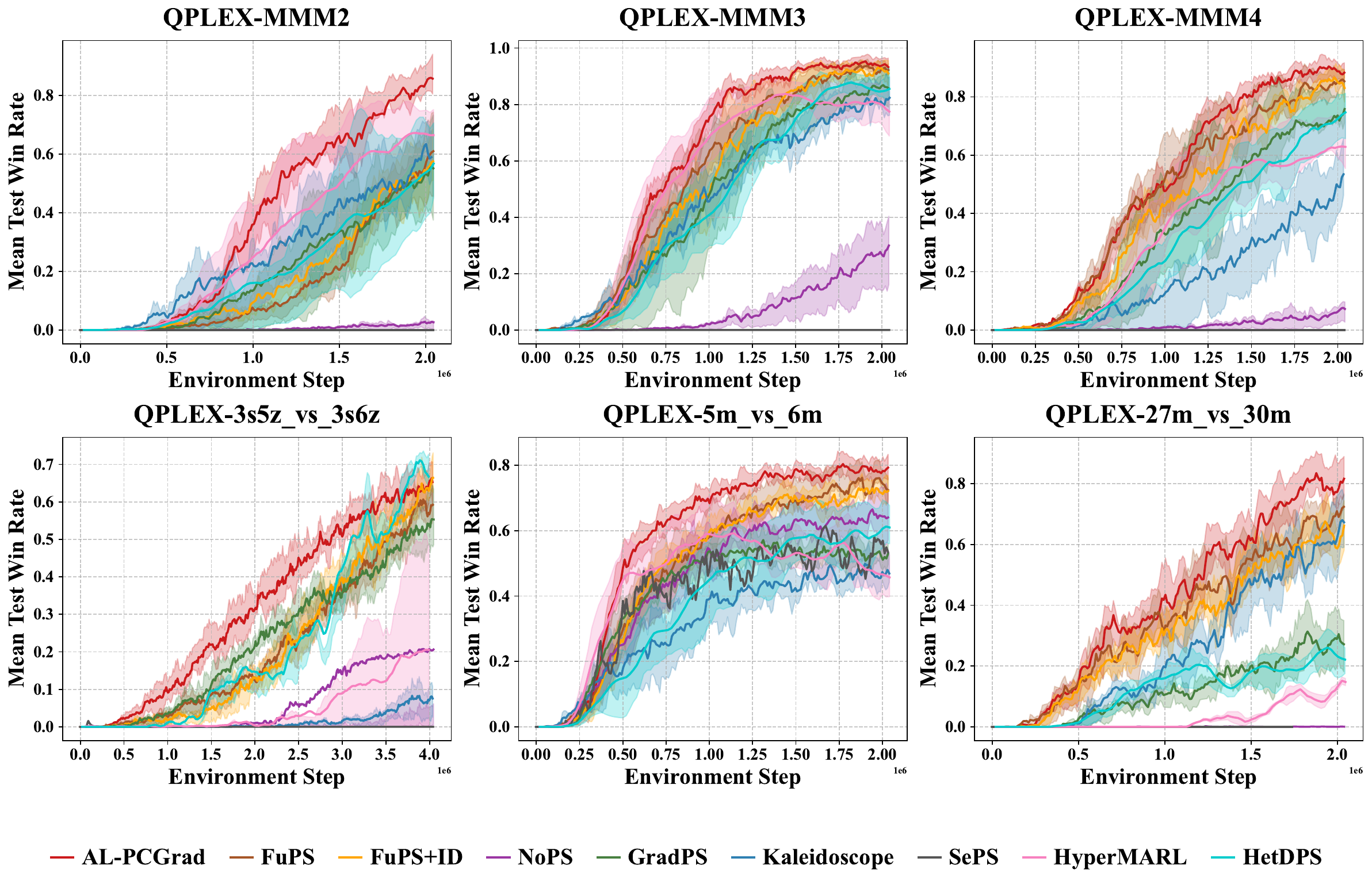}
\caption{ Results of PS methods with QPLEX in SMAC.}
\label{fig:qplex_main}
\end{figure}

\begin{figure}[t]
\centering
\reviewgraphic[scale=0.16]{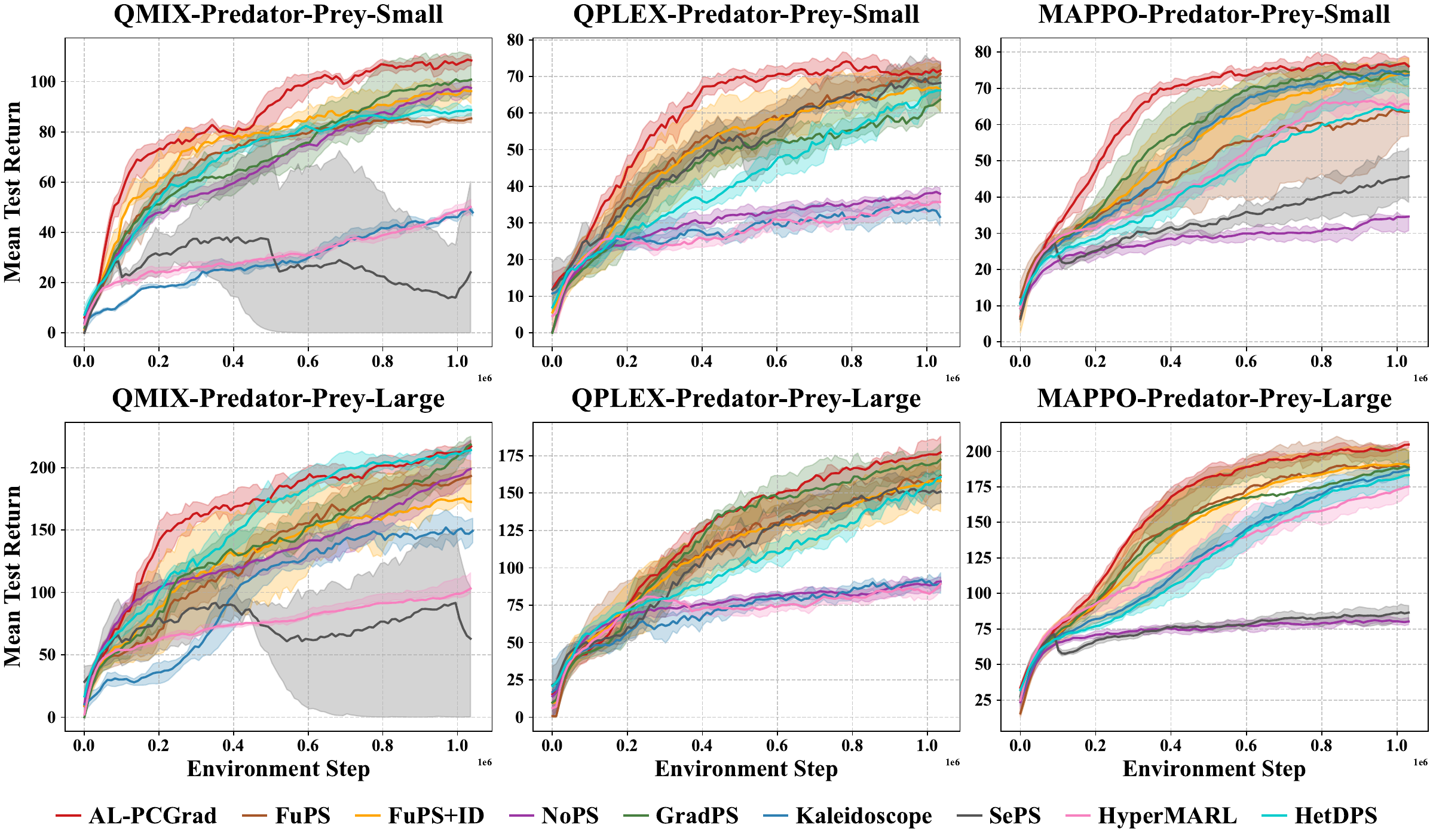}
\caption{Results of PP on QMIX, QPLEX, and MAPPO.}
\label{fig:predator-prey}
\end{figure}

\begin{figure}[t]
\centering
\reviewgraphic[scale=0.16]{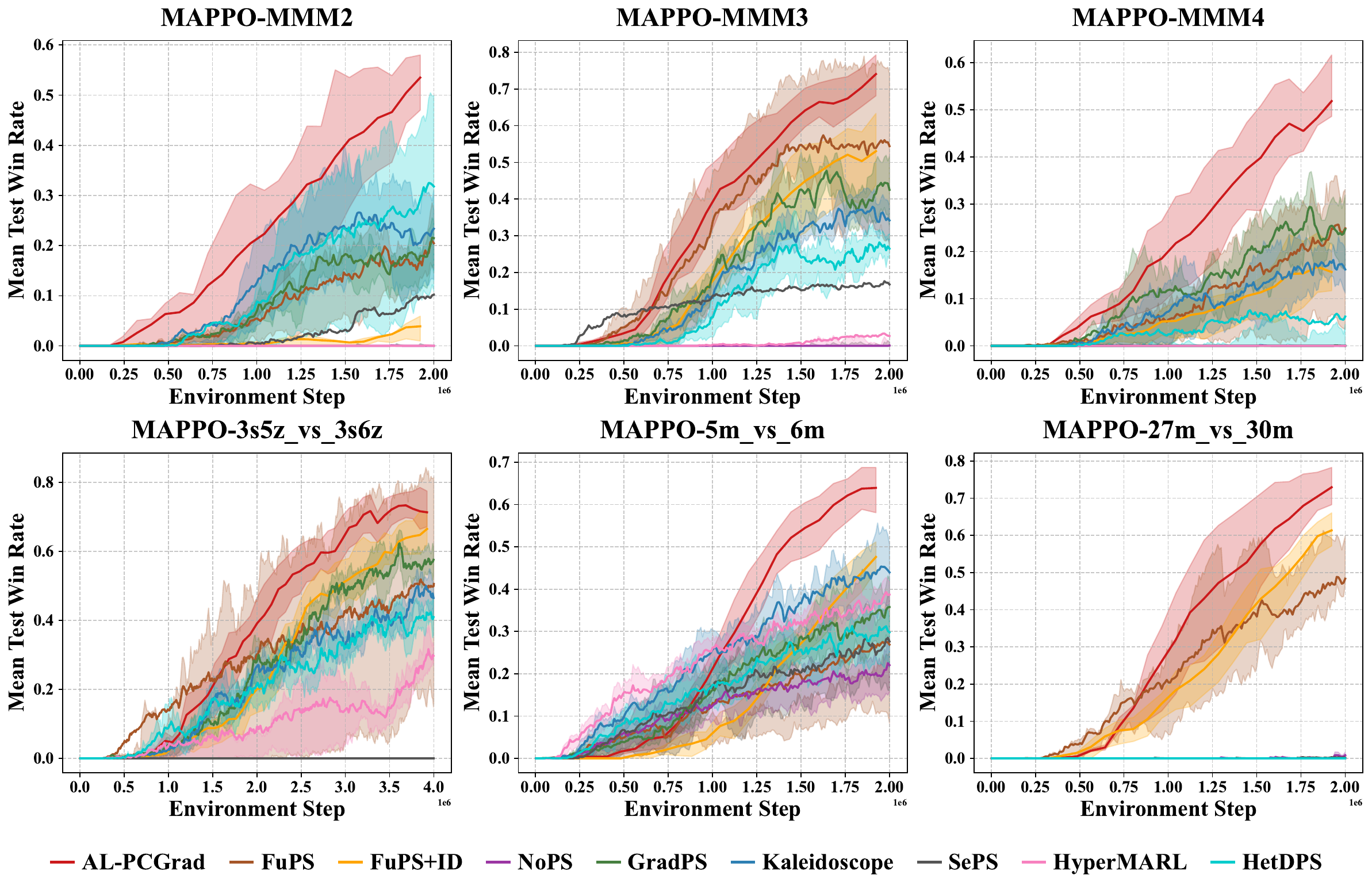}
\caption{Results of PS methods with MAPPO in SMAC.}
\label{fig:mappo_main}
\end{figure}

\begin{figure}[t]
\centering
\includegraphics[scale=0.17]{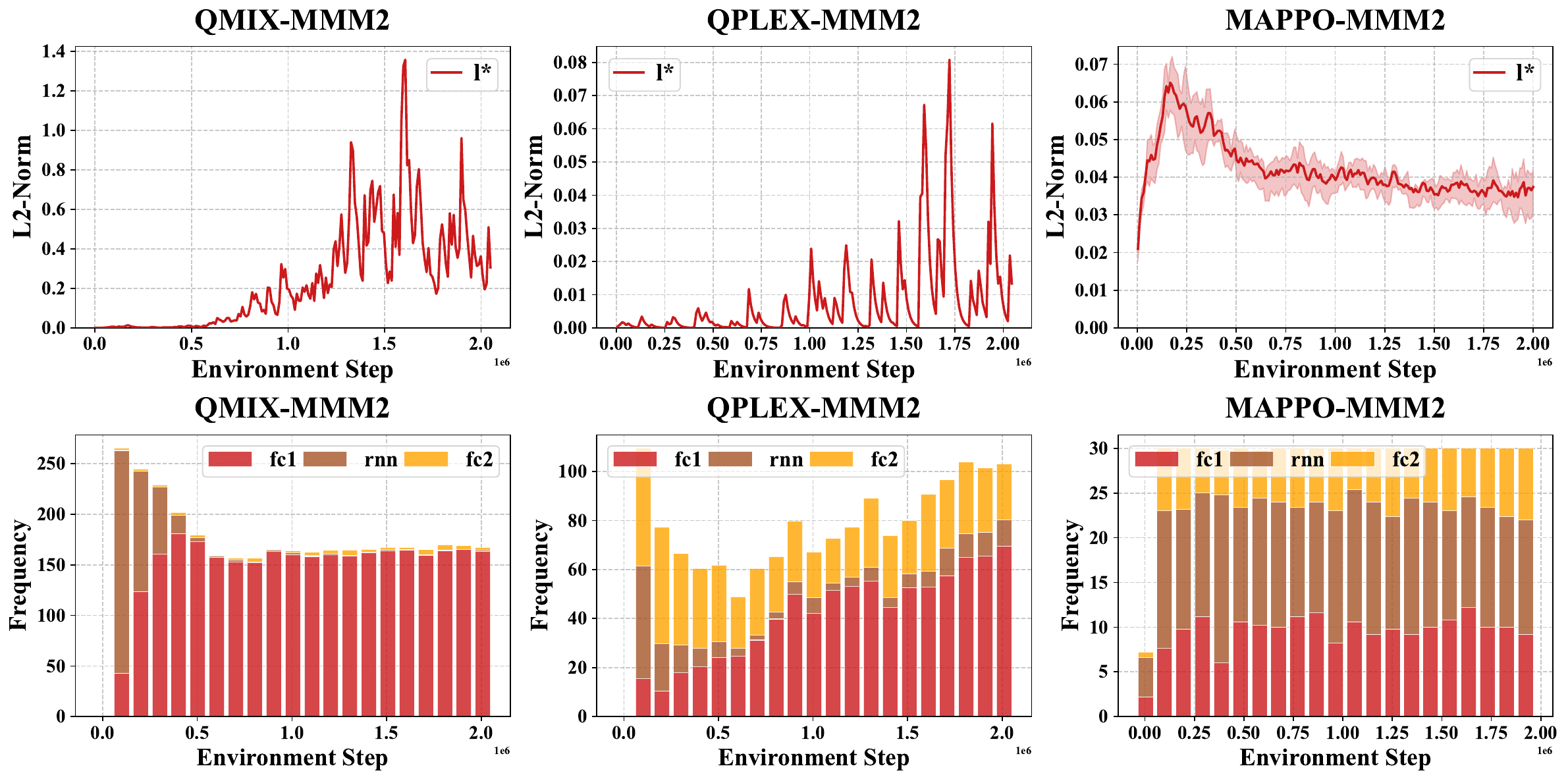}
\caption{Visualization of AL-PCGrad on \textit{MMM2}. Top: L2 norm of the gradient difference before and after projection. Bottom: Layer selection frequency during training.}
\label{fig:grad_analysis_vis}
\end{figure}

\subsection{Results on Value-Decomposition MARL}
Figs.~\ref{fig:qmix_main} and~\ref{fig:qplex_main} compare PS methods on SMAC. AL-PCGrad achieves the highest final test win rates on all six maps with QMIX and five of six with QPLEX, except \textit{3s5z\_vs\_3s6z}, where HetDPS performs better (69.7\% vs.\ 64.3\%). Among the baselines, FuPS shows the strongest overall performance, while GradPS, Kaleidoscope, HyperMARL, and HetDPS exhibit limited generalization across maps. Compared with FuPS, AL-PCGrad improves the average final test win rate by \textbf{29.2\%} under QMIX (74.3\% vs. 57.5\%) and by \textbf{12.7\%} under QPLEX (82.3\% vs. 73.0\%). Both improvements are statistically significant according to one-sided paired Wilcoxon signed-rank tests ($p<0.05$), with details provided in Appendix~\ref{app:additional-results}. Fig.~\ref{fig:predator-prey} presents the learning curves on PP. Averaged across the \textit{small} and \textit{large} variants, AL-PCGrad outperforms GradPS, the strongest baseline under both VD backbones, by 4.7\% with QMIX and 8.2\% with QPLEX in final test return (Table~\ref{tab:qmix_based_PP_median_iqr}).

\subsection{Results on Policy-Gradient MARL}
Fig.~\ref{fig:mappo_main} compares AL-PCGrad with PS methods under MAPPO. AL-PCGrad consistently achieves higher final test win rates and faster convergence across all SMAC scenarios. On average, AL-PCGrad improves the final test win rate by \textbf{59.6\%} over the strongest baseline FuPS+ID (60.8\% vs. 38.1\%). This improvement is statistically significant under a one-sided paired Wilcoxon signed-rank test ($p<0.05$), with details provided in Appendix~\ref{app:additional-results}. On PP, AL-PCGrad improves the average final test return across \textit{small} and \textit{large} by 5.4\% over FuPS+ID, the strongest MAPPO baseline (Fig.~\ref{fig:predator-prey} and Table~\ref{tab:qmix_based_PP_median_iqr}). These results demonstrate the effectiveness of AL-PCGrad under PG optimization and further support the generality of AL-GCM-MARL across different MARL paradigms.

We further analyze the relationship between layer-wise gradient conflicts and performance gains across backbones (Appendix~\ref{app:layer-conflict-gains}). Under MAPPO, increased gradient conflicts tend to precede actor-loss increases for more agents, whereas such increases occur less frequently with AL-PCGrad in paired updates (Appendix~\ref{app:conflict-outcomes}). Fig.~\ref{fig:grad_analysis_vis} further illustrates how AL-PCGrad adaptively selects conflict-prone layers and adjusts their gradients during training on \textit{MMM2}.

\subsection{Generality across Conflict Resolution Operators}

\begin{table}[!t]
\centering
\setlength{\tabcolsep}{1mm}
\begin{tabular}{l|cc|cc}
\toprule
\multirow{2}{*}{Method}
& \multicolumn{2}{c|}{QMIX}
& \multicolumn{2}{c}{MAPPO} \\
\cline{2-5}
& MMM2 & 27mvs30m
& MMM2 & 27mvs30m \\
\midrule
FuPS+ID     & 80 & 37 &  3 & 55 \\
\midrule
PCGrad     & 63 & 45 & 40 & 59 \\
AL-PCGrad  & 90 & 58 & 49 & 67 \\
\midrule
ConFIG     & 69 & 22 & 46 & 67 \\
AL-ConFIG  & 87 & 48 & 53 & 70 \\
\midrule
CAGrad     & 64 & 45 & 44 & 61 \\
AL-CAGrad  & 71 & 54 & 66 & 67 \\
\midrule
FAMO       & 61 & 24 & 36 & 62 \\
AL-FAMO    & 78 & 57 & 70 & 69 \\
\midrule
GCond      & 77 & 44 & 36 & 33 \\
AL-GCond   & 78 & 54 & 67 & 77 \\
\bottomrule
\end{tabular}
\caption{
Test win rates (\%) at 2M steps of conflict resolution methods and their AL-GCM-MARL instantiations (AL-X).
}
\label{tab:al_resolvers}
\end{table}

To evaluate the generality of AL-GCM-MARL across different conflict resolution operators, we select \textit{MMM2} for its heterogeneous unit composition and asymmetric team sizes, and \textit{27m\_vs\_30m} for its large-scale, numerically disadvantaged setting. As shown in Table~\ref{tab:al_resolvers}, directly applying existing conflict resolution operators under PS yields inconsistent improvements, with 8 of 20 cases failing to outperform FuPS+ID. In contrast, AL-GCM-MARL outperforms FuPS+ID in 17 of 20 cases, demonstrating its effectiveness across different operators. Under QMIX, AL-PCGrad achieves the best performance, outperforming FuPS+ID by \textbf{26.5\%} and vanilla PCGrad by \textbf{37.0\%}. Under MAPPO, AL-GCond performs best, improving upon FuPS+ID by \textbf{148.3\%} and vanilla GCond by \textbf{108.7\%}. These results support the general applicability of AL-GCM-MARL across different conflict resolution operators.

\subsection{Ablation Studies}

\begin{table}[t]
\centering
\setlength{\tabcolsep}{1mm}
\begin{tabular}{l|cc|cc}
\toprule
\multirow{2}{*}{Method}
& \multicolumn{2}{c|}{QMIX}
& \multicolumn{2}{c}{MAPPO} \\
\cline{2-5}
& MMM2 & 27mvs30m
& MMM2 & 27mvs30m \\
\midrule
FuNet-PC       & 63 & 45 & 40 & 59 \\
Fixed: 1       & 90 & 47 & 47 & 62 \\
Fixed: 2       & 75 & 35 & 43 & 54 \\
Fixed: 3       & 79 & 41 & 28 & 59 \\
Fixed: 1+2     & 71 & 46 & 40 & 62 \\
Fixed: 1+3     & 71 & 40 & 31 & 62 \\
Fixed: 2+3     & 71 & 37 & 35 & 61 \\
Top2-PC        & 87 & 48 & 47 & 35 \\
Top1-PC
               & \textbf{90} & \textbf{58} & \textbf{49} & \textbf{67} \\
\bottomrule
\end{tabular}
\caption{
Test win rates (\%) at 2M steps for adaptive conflict localization ablations.
These variants apply PCGrad to DRQN with 3-layers: \textit{fc1} (1), \textit{rnn} (2), and \textit{fc2} (3).
}
\label{tab:ablation}
\end{table}

\paragraph{Effect of Adaptive Conflict Localization.}
We compare \textit{Top1-PC} (AL-PCGrad, applying PCGrad to the most conflict-prone layer), \textit{Top2-PC} (applying PCGrad to the selected Top-2 conflict layers), \textit{FuNet-PC} (full-network PCGrad), and \textit{Fixed-layer-PC} (PCGrad on predefined layers). Since the evaluated agent networks contain three layers, Top2-PC corrects the two layers with the highest conflict ratios. As shown in Table~\ref{tab:ablation}, Top1-PC achieves the best performance across all backbones. Compared with the best-performing alternative strategy, Top1-PC improves the average win rate by \textbf{8.0\%} under QMIX (74.0\% vs. 68.5\%) and \textbf{6.4\%} under MAPPO (58.0\% vs. 54.5\%). The inferior performance of Top2-PC indicates that correcting more layers is not always beneficial, as it approaches full-network correction and weakens localized conflict mitigation. Fixed-layer variants also favor correcting the first layer over the second.

\begin{table}[!t]
\centering
\setlength{\tabcolsep}{1mm}
\begin{tabular}{l|cc|cc}
\toprule
\multirow{2}{*}{Strategy}
& \multicolumn{2}{c|}{QMIX}
& \multicolumn{2}{c}{MAPPO} \\
\cline{2-5}
& MMM2 & 27mvs30m
& MMM2 & 27mvs30m \\
\midrule
LTS + LR      & 76 & 29 & 48 & 50 \\
FL + TR       & 83 & 35 & 44 & 60 \\
FL + LR       & 86 & 40 & 29 & 53 \\
Tensor-only    & 72 & 30 & 37 & 60 \\
LTS + TR      & \textbf{90} & \textbf{58} & \textbf{49} & \textbf{67} \\
\bottomrule
\end{tabular}
\caption{
Test win rates (\%) at 2M steps for different conflict detection and projection strategies.
}
\label{tab:ablation_strategy}
\end{table}

\paragraph{Effect of Detection and Resolution Strategies.}
To analyze the impact of conflict detection and resolution strategies, we evaluate five variants. \textit{LTS+TR (AL-PCGrad)} detects the most conflict-prone layer using tensor-wise conflicts and projects each tensor independently. \textit{LTS+LR} uses the same detection with layer-level resolution, while \textit{FL+TR} and \textit{FL+LR} perform flattened-layer detection with tensor- and layer-level resolution, respectively. \textit{Tensor-only} selects only the most conflicting tensor.
As shown in Table~\ref{tab:ablation_strategy}, LTS+TR (AL-PCGrad) achieves the best performance, validating tensor-aware conflict detection and resolution. In contrast, Tensor-only performs poorly, indicating that single-tensor resolution is insufficient. Compared with the best alternative strategy, AL-PCGrad improves the average win rate by \textbf{17.5\%} under QMIX (74.0\% vs. 63.0\%) and \textbf{11.5\%} under MAPPO (58.0\% vs. 52.0\%), highlighting the effectiveness of adaptive localization and tensor-level resolution.

\subsection{Analysis of Computational Cost}

\begin{table}[t]
\centering
\setlength{\tabcolsep}{1mm}
\begin{tabular}{lcc}
\toprule
\textbf{Metric} & \textbf{QMIX} & \textbf{MAPPO} \\
\midrule
Parameter count (\% of FuPS+ID)
& 100.0 & 100.0 \\
Training time of FuPS+ID (hours)
& 4.79 & 2.70 \\
Training time of AL-PCGrad (hours)
& 5.76 & 2.87 \\

\bottomrule
\end{tabular}
\caption{Average parameter utilization and training time comparison across six SMAC maps.}
\label{tab:computational_cost}
\end{table}

Table~\ref{tab:computational_cost} summarizes the computational costs, with detailed results provided in Appendix~\ref{app:computational-overhead}. From Table~\ref{tab:computational_cost}, we can see that AL-PCGrad maintains the same agent-side parameter count as FuPS+ID under both QMIX and MAPPO. Compared with FuPS+ID, AL-PCGrad increases the average training time by 0.97h under QMIX and 0.17h under MAPPO across six SMAC maps. These results indicate that AL-PCGrad preserves parameter efficiency with modest training overhead.

\section{Conclusion}
In this paper, we proposed AL-GCM-MARL, a general structure-aware gradient conflict mitigation framework for PS-MARL. By localizing conflicts to the most conflict-prone layer and performing tensor-level resolution, AL-GCM-MARL mitigates potential optimization interference during shared optimization. Extensive experiments show that the framework is compatible with different conflict resolution operators and MARL backbones, improving cooperative performance while preserving PS parameter efficiency.

\section*{Acknowledgments}
This work was supported in part by the National Natural Science Foundation of China under Grant 62306063, Grant 62306062, and Grant 62576078, and in part by the Fundamental Research Funds for the Central Universities under Grant ZYGX2024XJ033 and Grant ZYGX2024XJ034.

\begingroup
\let\reviewbibitem\bibitem
\renewcommand{\bibitem}[2][]{\color{black}\reviewbibitem[#1]{#2}\ifcsname ReviewAddBib#2\endcsname\color{red}\fi}
\bibliography{aaai2027}
\endgroup

\clearpage
\onecolumn
\appendix

\setcounter{secnumdepth}{2}
\makeatletter\let\reviewsecformat\@seccntformat
\def\@seccntformat#1{\textcolor{black}{\reviewsecformat{#1}}}\makeatother
\captionsetup[table]{labelformat=revisionnumber}
\renewcommand{\thesection}{\Alph{section}}
\renewcommand{\thesubsection}{\thesection.\arabic{subsection}}
\renewcommand{\thealgorithm}{\thesection.\arabic{algorithm}}

\setcounter{figure}{0}
\setcounter{table}{0}
\setcounter{algorithm}{0}

\renewcommand{\thefigure}{\thesection.\arabic{figure}}
\renewcommand{\thetable}{\thesection.\arabic{table}}

\makeatletter
\@addtoreset{figure}{section}
\@addtoreset{table}{section}
\@addtoreset{algorithm}{section}
\makeatother

\section*{Appendix}

\section{Empirical Analysis of Gradient Conflicts in MARL}
\begingroup
\raggedbottom

\subsection{Persistent Gradient Conflicts in Shared Agents}

We investigate the gradient behavior of QMIX, QPLEX, and MAPPO during training with parameter sharing (PS) under the \textit{MMM2}, \textit{MMM3}, \textit{MMM4}, \textit{3s5z\_vs\_3s6z}, \textit{5m\_vs\_6m}, and \textit{27m\_vs\_30m} scenarios in SMAC. Specifically, we choose two training stages middle (around 1M steps) and late (around 2M steps) and compute the pairwise cosine similarity between agent-wise gradients $\{g_{s,k}\}_{k=1}^{K}$ accordingly. The results are visualized as heatmaps in Fig.~\ref{fig:heat_map_qmix} (for QMIX), Fig.~\ref{fig:heat_map_qplex} (for QPLEX), and Fig.~\ref{fig:heat_map_mappo} (for MAPPO). These results reveal persistent and substantial inter-agent gradient conflicts throughout training.

\begin{figure}[H]
    \centering
    \includegraphics[width=.70\linewidth]{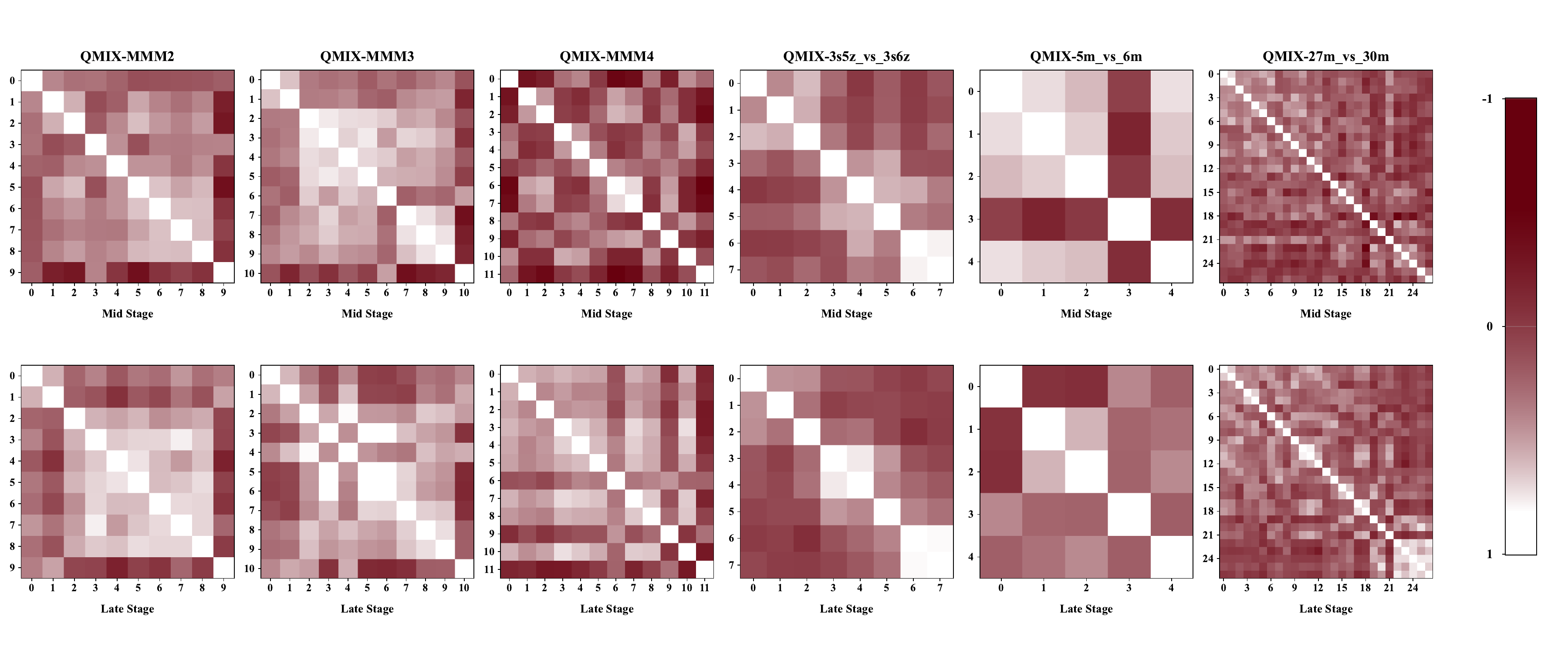}
    \caption{Pairwise cosine similarity between agent-wise gradients $\{g_{s,k}\}_{k=1}^{K}$ in QMIX with PS across six SMAC maps. Results are reported for the middle and late training stages. Darker colors indicate stronger inter-agent gradient conflicts.}
    \label{fig:heat_map_qmix}
    \par\medskip
    \includegraphics[width=.70\linewidth]{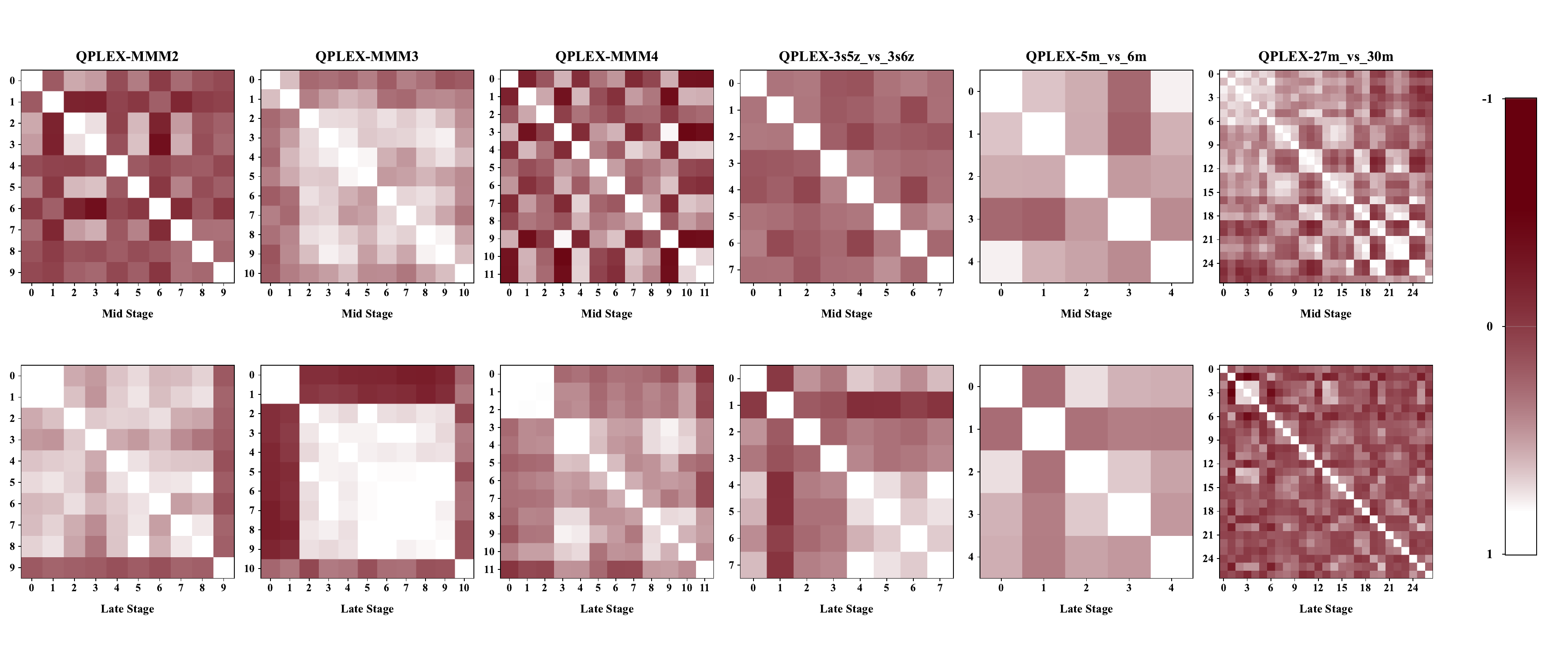}
    \caption{Pairwise cosine similarity between agent-wise gradients $\{g_{s,k}\}_{k=1}^{K}$ in QPLEX with PS across six SMAC maps. Results are reported for the middle and late training stages. Darker colors indicate stronger inter-agent gradient conflicts.}
    \label{fig:heat_map_qplex}
    \par\medskip
    \includegraphics[width=.70\linewidth]{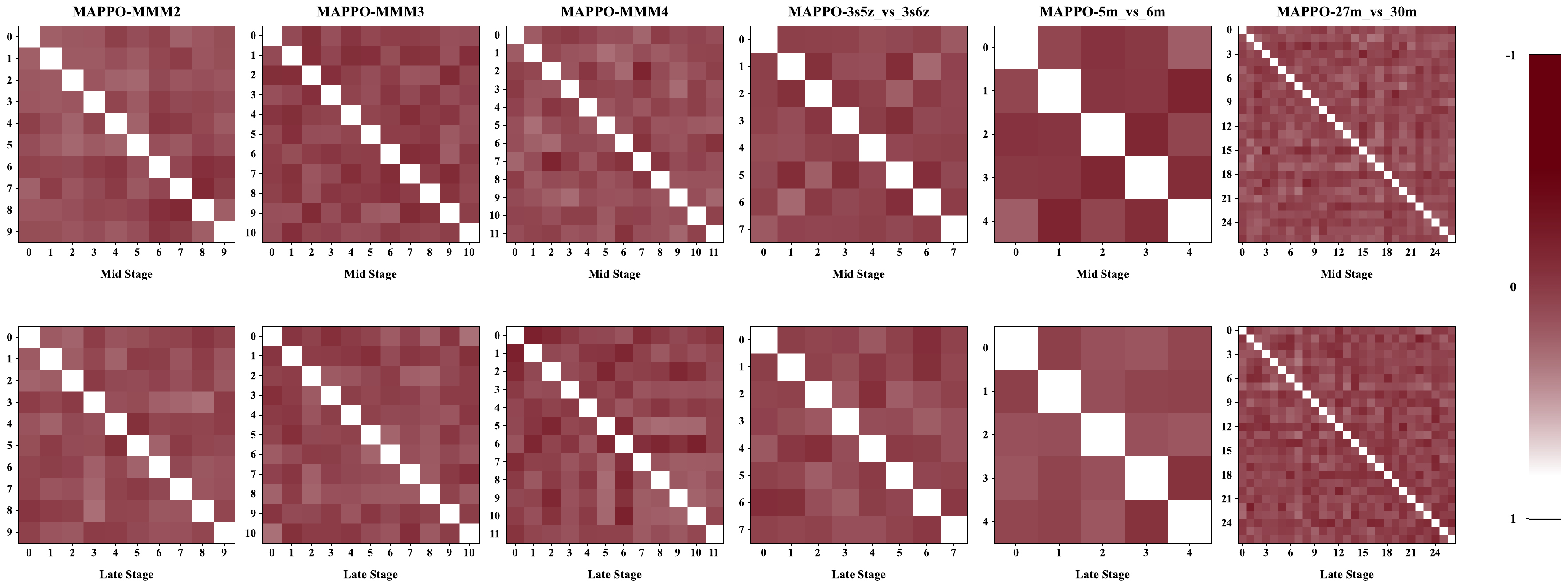}
    \caption{Pairwise cosine similarity between agent-wise gradients $\{g_{s,k}\}_{k=1}^{K}$ in MAPPO with PS across six SMAC maps. Results are reported for the middle and late training stages. Darker colors indicate stronger inter-agent gradient conflicts.}
    \label{fig:heat_map_mappo}
\end{figure}

\clearpage
\subsection{Structural Patterns of Gradient Conflicts in MARL}\label{app:structural-patterns}

We empirically demonstrate that gradient conflicts in MARL exhibit a clear and structural pattern, and provide evidence supporting the following key observations. \begin{itemize} \item Conflicts are concentrated in specific layers. \item The most conflict-prone layer varies during training. \item Gradient scale imbalance across tensors. \item Mismatch between full network and tensor level conflicts. \end{itemize} \par These observations are illustrated in Fig.~\ref{fig:conflict_analysis_qmix}, Fig.~\ref{fig:part_and_whole_conflict_qmix} for QMIX; Fig.~\ref{fig:conflict_analysis_qplex}, Fig.~\ref{fig:part_and_whole_conflict_qplex} for QPLEX; and Fig.~\ref{fig:conflict_analysis_mappo}, Fig.~\ref{fig:part_and_whole_conflict_mappo} for MAPPO.

\begin{figure}[!htb]
    \centering
    \includegraphics[width=.84\linewidth]{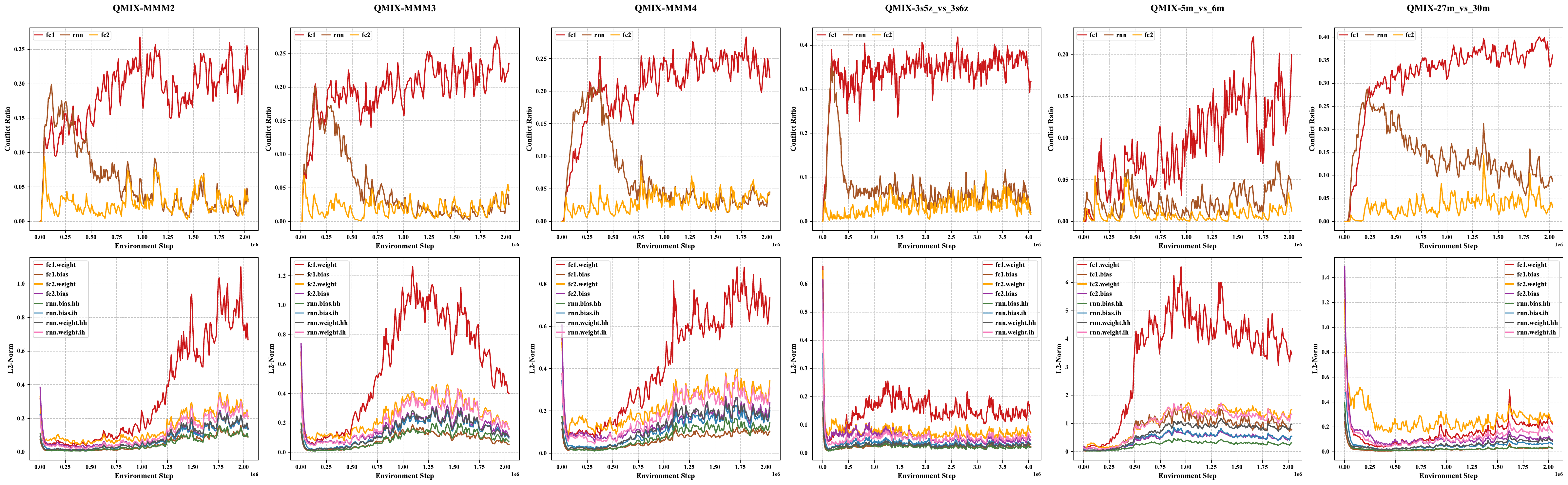}
    \caption{Conflict analysis under QMIX. Top: conflict ratios (CR) for layers \texttt{fc1}, \texttt{rnn}, and \texttt{fc2}. Bottom: $\ell_2$ norm of gradients for each parameter tensor. Columns correspond to SMAC maps: \textit{MMM2}, \textit{MMM3}, \textit{MMM4}, \textit{3s5z\_vs\_3s6z}, \textit{5m\_vs\_6m}, and \textit{27m\_vs\_30m}.}
    \label{fig:conflict_analysis_qmix}
    \par\medskip
    \includegraphics[width=.84\linewidth]{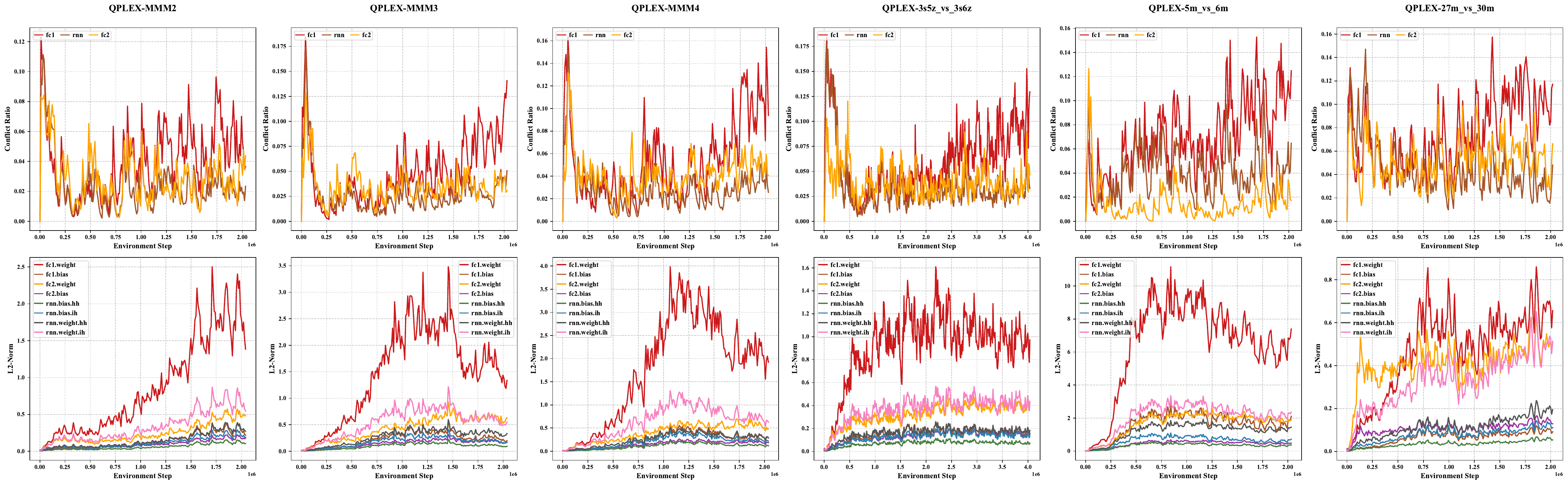}
    \caption{Conflict analysis under QPLEX. Top: conflict ratios (CR) for layers \texttt{fc1}, \texttt{rnn}, and \texttt{fc2}. Bottom: $\ell_2$ norm of gradients for each parameter tensor. Columns correspond to SMAC maps: \textit{MMM2}, \textit{MMM3}, \textit{MMM4}, \textit{3s5z\_vs\_3s6z}, \textit{5m\_vs\_6m}, and \textit{27m\_vs\_30m}.}
    \label{fig:conflict_analysis_qplex}
    \par\medskip
    \includegraphics[width=.84\linewidth]{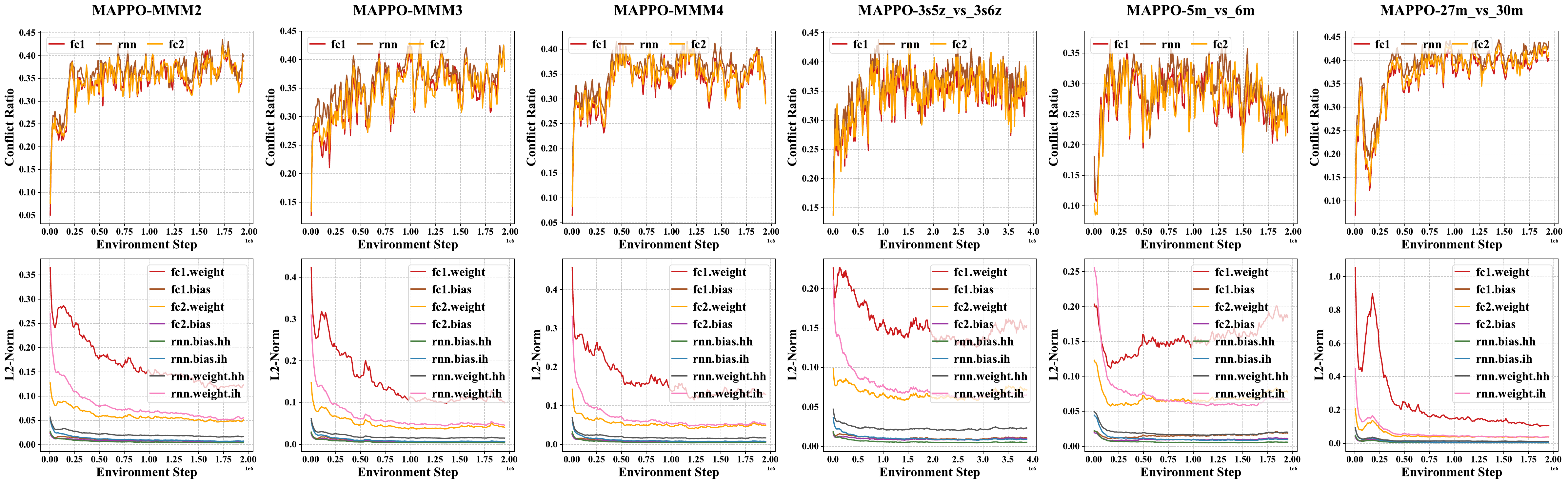}
    \caption{Conflict analysis under MAPPO. Top: conflict ratios (CR) for layers \texttt{fc1}, \texttt{rnn}, and \texttt{fc2}. Bottom: $\ell_2$ norm of gradients for each parameter tensor. Columns correspond to SMAC maps: \textit{MMM2}, \textit{MMM3}, \textit{MMM4}, \textit{3s5z\_vs\_3s6z}, \textit{5m\_vs\_6m}, and \textit{27m\_vs\_30m}.}
    \label{fig:conflict_analysis_mappo}
\end{figure}
\clearpage

\begin{figure}[!htb]
    \centering
    \includegraphics[width=.96\linewidth]{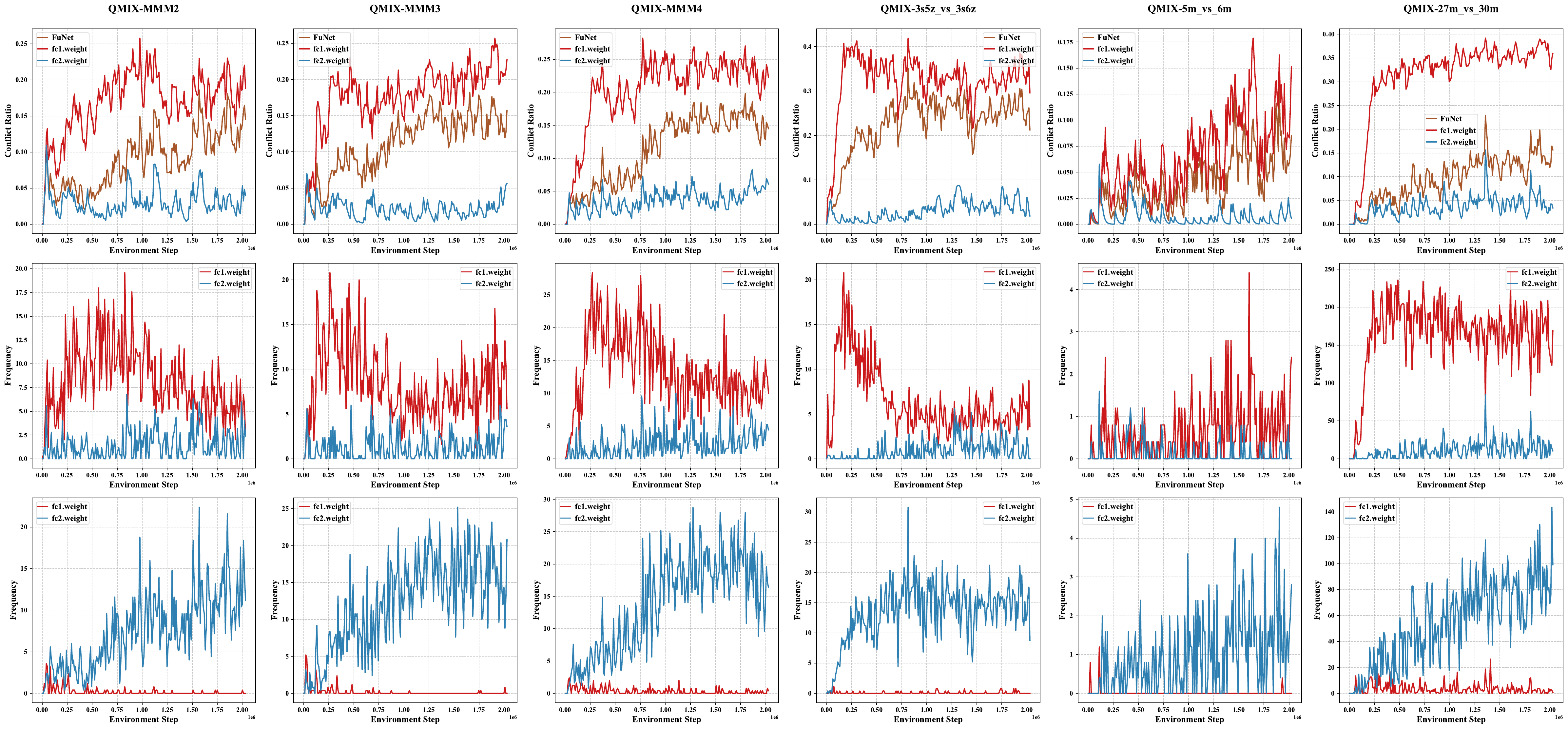}
    \caption{First row: Conflict ratio (CR) for \texttt{fc1}, \texttt{fc2}, and the full network. Second row: Frequency of instances where a layer exhibits gradient conflict while the full network does not. Third row: Frequency of instances where the full network exhibits gradient conflict while individual layers do not. Columns correspond to different SMAC maps under the QMIX backbone.}
    \label{fig:part_and_whole_conflict_qmix}
    \par\medskip
    \includegraphics[width=.96\linewidth]{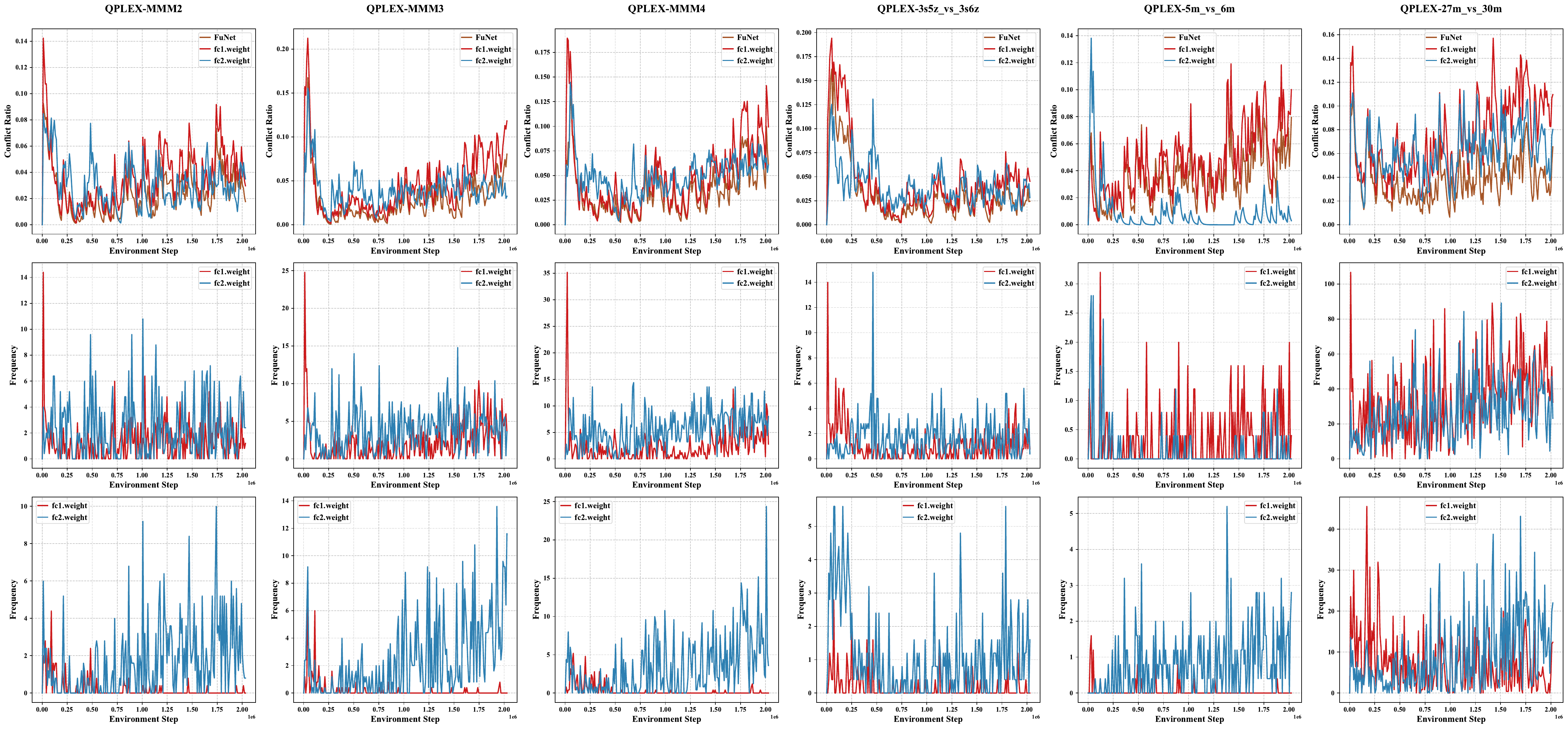}
    \caption{First row: Conflict ratio (CR) for \texttt{fc1}, \texttt{fc2}, and the full network. Second row: Frequency of instances where a layer exhibits conflict while the full network does not. Third row: Frequency of instances where the full network exhibits conflict while individual layers do not. Columns correspond to different SMAC maps under the QPLEX backbone.}
    \label{fig:part_and_whole_conflict_qplex}
\end{figure}
\clearpage

\begin{figure}[!htb]
    \centering
    \includegraphics[width=.96\linewidth]{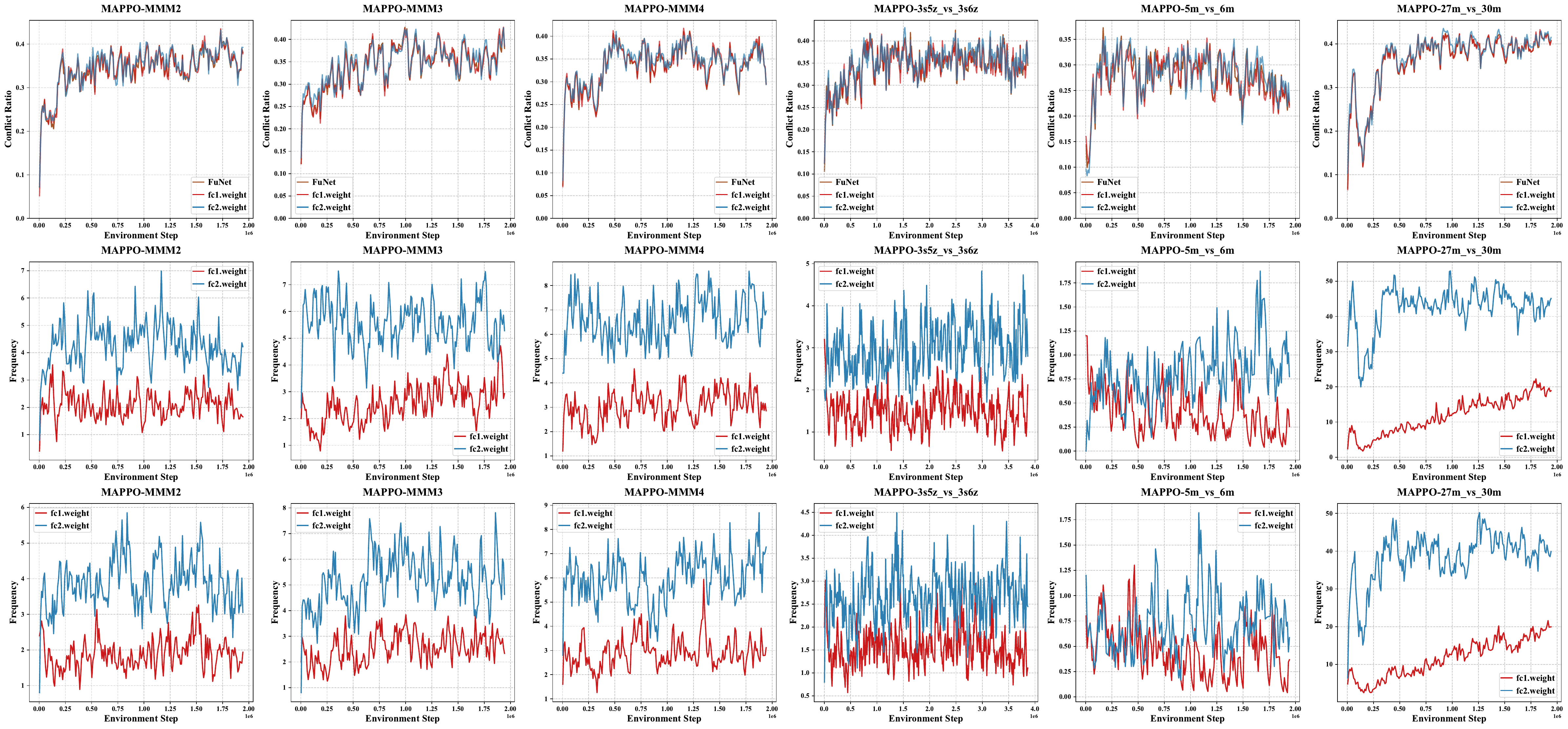}
    \caption{First row: Conflict ratio (CR) for \texttt{fc1}, \texttt{fc2}, and the full network. Second row: Frequency of instances where a layer exhibits conflict while the full network does not. Third row: Frequency of instances where the full network exhibits conflict while individual layers do not. Columns correspond to different SMAC maps under the MAPPO backbone.}
    \label{fig:part_and_whole_conflict_mappo}
\end{figure}

\clearpage

\endgroup

\section{The Implementation of AL-PCGrad}
\label{app:alpcgrad-implementation}\label{app:alpcgrad-update}

AL-PCGrad is an instantiation of AL-GCM-MARL with PCGrad as the conflict resolution operator. The key difference from vanilla PCGrad is that AL-PCGrad does not apply projection to the full shared network. Instead, it first computes layer-wise conflict ratios, selects the most conflict-prone layer, and then applies PCGrad independently to each tensor in that layer. Gradients of all other layers are kept as the original aggregated shared gradients. This design follows the structural conflict patterns observed in Section~A and preserves the original parameter-sharing architecture.

The overall learning processes of AL-PCGrad are summarized in Algorithm~\ref{alg:al-pcgrad}.

\begin{algorithm}[H]
\caption{AL-PCGrad for MARL}
\label{alg:al-pcgrad}
\begin{algorithmic}[1]

\STATE \textbf{Input:} Layer-wise parameter groups $\{ T_1, \dots, T_L \}$; number of agents $K$
\STATE \textbf{Initialize:} A MARL algorithm $\mathbb{A}$ with shared parameters $\boldsymbol{\theta}_s$ and loss $\mathcal{L}$

\WHILE{training}
    \STATE Collect environment data using algorithm $\mathbb{A}$
    \STATE Compute loss $\mathcal{L}$ and back-propagate to obtain agent gradients $\{g_{s,k}\}_{k=1}^{K}$

    \FOR{each layer $l \in \{1, \dots, L\}$}
        \STATE Compute the conflict ratio $\text{CR}(l)$ based on pairwise cosine similarity
    \ENDFOR
    \STATE Identify the most conflict-prone layer: $l^* = \arg\max_l \text{CR}(l)$

    \FOR{each tensor $t \in T_{l^*}$}
        \FOR{$i = 1$ to $K$}
            \STATE Set $g_{i,t}^{(l^*,0), pc} \gets g_{i,t}^{(l^*)}$
            \FOR{$m = 1$ to $K$}
                \STATE Sample $j \sim \text{Uniform}(\{1, \dots, K\})$
                \IF{$g_{i,t}^{(l^*,m-1), pc} \cdot g_{j,t}^{(l^*)} < 0$}
                    \STATE $g_{i,t}^{(l^*,m), pc} \gets g_{i,t}^{(l^*,m-1), pc} - \dfrac{g_{i,t}^{(l^*,m-1), pc} \cdot g_{j,t}^{(l^*)}}{\|g_{j,t}^{(l^*)}\|^2} g_{j,t}^{(l^*)}$
                \ELSE
                    \STATE $g_{i,t}^{(l^*,m), pc} \gets g_{i,t}^{(l^*,m-1), pc}$
                \ENDIF
            \ENDFOR
        \ENDFOR
        \STATE Aggregate the projected tensor: $g_t^{(l^*), pc} \gets \sum_{k=1}^{K} g_{k,t}^{(l^*,K), pc}$
    \ENDFOR

    \STATE Concatenate the projected tensors: $g^{(l^*), pc} \gets \texttt{Concat}(\{g_t^{(l^*), pc}\}_{t \in T_{l^*}})$

    \FOR{each $l \ne l^*$}
        \STATE Aggregate the unmodified gradients: $g^{(l)} \gets \sum_{k=1}^{K} g_k^{(l)}$
    \ENDFOR

    \STATE Form the full gradient: $g_{s,AL} \gets \texttt{Concat}(g^{(1)}, \dots, g^{(l^*), pc}, \dots, g^{(L)})$
    \STATE Apply $g_{s,AL}$ to update $\boldsymbol{\theta}_s$

\ENDWHILE

\end{algorithmic}
\end{algorithm}
\FloatBarrier

\section{Experimental Details}
\raggedbottom

\subsection{Benchmark Environments}

\textbf{Predator-Prey.}
The Predator-Prey environment is a grid-based cooperative task where predators seek to capture two types of prey: hares and stags. Hares can be captured individually, yielding a small team reward of $+2$, whereas stags require coordinated actions from at least two agents and provide a higher reward of $+10$. In addition, a subset of unobservable special predators receive the higher reward even when capturing hares. The objective is to maximize cumulative team reward within a fixed time horizon. We evaluate two environment configurations (\textit{small} and \textit{large}) with varying densities of predators and prey, as summarized in Table~\ref{tab:predator_prey}.

\begin{table}[H]
    \centering
    \caption{Predator-Prey environment configurations.}
    \label{tab:predator_prey}
    \begin{tabular}{c|c|c|c|c|c|c|c}
        \toprule
        \textbf{Map} & \textbf{Predators} & \textbf{Special} & \textbf{Stags} & \textbf{Hares} & \textbf{Size} & \textbf{Stag Rew.} & \textbf{Hare Rew.} \\
        \midrule
        Small & 6  & 2 & 6  & 6  & $20 \times 20$ & +10 & +2 \\
        Large & 15 & 5 & 15 & 15 & $30 \times 30$ & +10 & +2 \\
        \bottomrule
    \end{tabular}\end{table}

\textbf{StarCraft Multi-Agent Challenge (SMAC).}
We evaluate our method in the StarCraft Multi-Agent Challenge (SMAC) environment, a widely used benchmark for cooperative MARL based on the StarCraft II game engine. In SMAC, decentralized agents independently control individual units and must coordinate to defeat built-in AI opponents. The specific scenarios used in our experiments are listed in Table~\ref{tab:smac}.

These scenarios are selected for their high difficulty and diverse coordination requirements, making them particularly well suited to analyze gradient conflicts and expose the limitations of PS. Specifically, the \textit{5m\_vs\_6m} scenario features homogeneous agents operating under a numerical disadvantage, requiring fine-grained micromanagement. The \textit{MMM2}, \textit{MMM3}, \textit{MMM4} and \textit{3s5z\_vs\_3s6z} scenarios introduce agent heterogeneity and asymmetry, necessitating complex inter-agent coordination. The \textit{27m\_vs\_30m} scenario involves large-scale control of homogeneous units.

\begin{table}[H]
    \centering
    \small
    \caption{SMAC Scenario Overview.}
    \label{tab:smac}
    \setlength{\tabcolsep}{4.5pt}
    \begin{tabular}{ccccc}
        \toprule
        \textbf{Name} & \textbf{Difficulty} & \textbf{Ally Units} & \textbf{Enemy Units} & \textbf{Type} \\
        \midrule
        5m\_vs\_6m & Hard & 5 Marines & 6 Marines & Asymmetric \& Homogeneous \\
        MMM2 & Super Hard & 1 Medivac, 2 Marauders, 7 Marines & 1 Medivac, 3 Marauders, 8 Marines & Asymmetric \& Heterogeneous \\
        MMM3 & Super Hard & 1 Medivac, 2 Marauders, 8 Marines & 1 Medivac, 3 Marauders, 9 Marines & Asymmetric \& Heterogeneous \\
        MMM4 & Super Hard & 1 Medivac, 3 Marauders, 8 Marines & 1 Medivac, 4 Marauders, 9 Marines & Asymmetric \& Heterogeneous \\
        27m\_vs\_30m & Super Hard & 27 Marines & 30 Marines & Asymmetric \& Homogeneous \\
        3s5z\_vs\_3s6z & Super Hard & 3 Stalkers \& 5 Zealots & 3 Stalkers \& 6 Zealots & Asymmetric \& Heterogeneous \\
        \bottomrule
    \end{tabular}
\end{table}

\FloatBarrier

\subsection{Evaluation Protocols and Baselines}\label{app:evaluation-protocols}

\paragraph{SMAC Setup.}

Our main comparison of parameter-sharing methods covers six SMAC maps: \textit{MMM2}, \textit{MMM3}, \textit{MMM4}, \textit{3s5z\_vs\_3s6z}, \textit{5m\_vs\_6m}, and \textit{27m\_vs\_30m}. Following the standard SMAC protocol~\cite{samvelyan2019starcraft}, we measure the test win rate over evaluation episodes with exploration disabled.

\paragraph{Predator-Prey Setup.}
We evaluate QMIX, QPLEX, and MAPPO on the Small and Large Predator-Prey tasks. We measure performance by the mean test return over evaluation episodes with exploration disabled. Unless otherwise specified, the experiments use the same architecture and optimization settings as on SMAC.

\begin{table}[H]
\centering
\caption{Evaluation protocols for the learning curves in Figs.~\ref{fig:qmix_main}--\ref{fig:mappo_main} of the main text.}
\label{tab:benchmark_protocol}
\footnotesize
\setlength{\tabcolsep}{5pt}
\begin{tabular}{lcccc}
\toprule
\textbf{Benchmark} & \textbf{Backbone} & \textbf{Steps shown} & \textbf{Eval. Episodes} & \textbf{Metric} \\
\midrule
SMAC (other five maps) & QMIX/QPLEX/MAPPO & 2M & 32 & Test win rate \\
SMAC (\textit{3s5z\_vs\_3s6z}) & QMIX/QPLEX/MAPPO & 4M & 32 & Test win rate \\
Predator-Prey & QMIX/QPLEX/MAPPO & 1M & 32 & Test return \\
\bottomrule
\end{tabular}
\end{table}

\paragraph{Learning curves.}
Figures~\ref{fig:qmix_main}--\ref{fig:mappo_main} in the main text show test win rates on SMAC and test returns on Predator-Prey (PP). For these curves, we align runs by evaluation index. At each evaluation checkpoint, the line shows the mean across all $n=5$ runs for that method and task. To obtain the shaded band, we remove the lowest $\lceil 0.2n\rceil$ and the highest $\lceil 0.2n\rceil$ observations and use the range of the remaining values.

\paragraph{Final scores.}Tables~\ref{tab:qmix_based_SMAC}--\ref{tab:qmix_based_PP_median_iqr} report final SMAC win rates and PP returns as the cross-run mean $\pm$ standard deviation.

\paragraph{Backbone and method settings.}
To ensure reproducibility and fair comparisons, we provide the backbone and method-specific hyperparameters used in all experiments. Unless otherwise specified, all methods follow the default training configurations of their corresponding backbones and official implementations. Backbone-level hyperparameters, including network architectures, optimizers, learning rates, and training schedules, are shared across compared methods.

For parameter-sharing baselines, we use the released implementations and their recommended configurations. Method-specific hyperparameters are kept consistent with the original implementations whenever available, without additional task-specific tuning. For AL-GCM-MARL, the introduced hyperparameters are limited to conflict mitigation, including the conflict localization strategy and the selected conflict resolution operator. In particular, AL-PCGrad applies adaptive layer-wise localization and tensor-level PCGrad while preserving the original backbone architecture.

Table~\ref{tab:backbone_hparams} gives the shared backbone settings. Table~\ref{tab:ps_hparams} summarizes the settings across parameter-sharing methods. Tables~\ref{tab:basic_ps_hyperparams} and~\ref{tab:adaptive_ps_hyperparams} give the configurations for individual methods, including details specific to each backbone.

\begin{table}[H]
\centering
\caption{Backbone hyperparameters.}
\label{tab:backbone_hparams}
\footnotesize
\setlength{\tabcolsep}{5pt}
\renewcommand{\arraystretch}{1.12}
\begin{tabular}{lcccccc}
\toprule
\textbf{Backbone} & \textbf{Agent} & \textbf{Optimizer} & \textbf{LR} & \textbf{$\gamma$} & \textbf{Exploration / PPO} & \textbf{Other} \\
\midrule
QMIX &
DRQN, GRU(64) &
RMSprop &
$5{\times}10^{-4}$ &
0.99 &
$\epsilon$: $1.0{\rightarrow}0.05$ over 50K &
buffer 5000; batch 32; target 200 \\
QPLEX &
DRQN, GRU(64) &
RMSprop &
$5{\times}10^{-4}$ &
0.99 &
$\epsilon$: $1.0{\rightarrow}0.05$ over 50K &
Qatten: 4 kernels, 4 heads, reg. $10^{-3}$ \\
MAPPO &
RNN, hidden 64 &
Adam &
$5{\times}10^{-4}$ &
0.99 &
clip 0.2; GAE $\lambda=0.95$ &
PPO epoch 15; entropy 0.01; value coef. 1.0 \\
\bottomrule
\end{tabular}
\end{table}

\begin{table}[H]
\centering
\caption{Method-specific parameter-sharing hyperparameters.}
\label{tab:ps_hparams}
\footnotesize
\setlength{\tabcolsep}{4pt}
\renewcommand{\arraystretch}{1.12}
\begin{tabularx}{\linewidth}{@{}ll>{\raggedright\arraybackslash}X@{}}
\toprule
\textbf{Method} & \textbf{Applied Backbones} & \textbf{Core Hyperparameters} \\
\midrule
AL-PCGrad &
QMIX, QPLEX, MAPPO &
\texttt{fixer=pc\_grad}; \texttt{fix\_mode=adaptive}; value-based \texttt{top\_k=1}; groups: FC1, RNN, FC2 \\
FuPS &
QMIX, QPLEX &
full sharing; \texttt{obs\_agent\_id=False} \\
FuPS+ID &
QMIX, QPLEX, MAPPO &
full sharing with one-hot agent ID; default PS setting \\
NoPS &
QMIX, QPLEX &
independent agent networks; \texttt{mac=independent} \\
GradPS &
QMIX, QPLEX, MAPPO &
official value-based defaults; MAPPO: $K=3$, share period 20, reset prob. 0, update interval 1 \\
Kaleidoscope &
QMIX, QPLEX, MAPPO &
SMAC: deque 100, div. coef. 5.0, reset 1M, reset ratio 0.2; MAPPO: 2 mask layers, div. coef. 0.1 \\
SePS &
QMIX, QPLEX &
official selective-sharing defaults \\
HyperMARL &
QMIX, QPLEX, MAPPO &
embedding 64; hypernet hidden 64; init. scale $\sqrt{2}$; no agent ID for value-based runs \\
HetDPS &
QMIX, QPLEX, MAPPO &
value-based: interval 50K, CVAE latent 8, max samples 4096; MAPPO: interval 20, VAE latent 40 \\
\bottomrule
\end{tabularx}
\end{table}

\paragraph{arameter-sharing baselines.}

To isolate the effect of parameter sharing (PS), all PS methods are incorporated into their respective backbones by modifying only the agent parameter sharing or parameter generation strategy. All other components, including network architectures, optimizers, training schedules, and hyperparameters, are kept identical to the corresponding original implementations to ensure fair comparisons. We evaluate the following representative PS baselines.

\begin{itemize}
    \item \textbf{FuPS} [Samvelyan et al., 2019]: Fully shared agent networks implemented via PyMARL\footnote{\url{https://github.com/oxwhirl/pymarl}} by disabling the \texttt{agent\_id} input.
    \item \textbf{FuPS+ID:} The default PyMARL implementation of PS, where each agent receives a one-hot ID appended to its input.
    \item \textbf{GradPS} [Qin et al., 2025]: Dynamically clones neurons whose updates are canceled by gradient conflicts, using the official implementation\footnote{\url{https://github.com/xmu-rl-3dv/GradPS}}.
    \item \textbf{SePS} [Christianos et al., 2021]: Learns soft parameter masks to selectively share parameters, based on the official code\footnote{\url{https://github.com/uoe-agents/seps}}.
    \item \textbf{Kaleidoscope} [Li et al., 2024b]: Dynamically composes each agent's network from shared and private modules, using its official implementation\footnote{\url{https://github.com/LXXXXR/Kaleidoscope}}.
    \item \textbf{HetDPS}[Hu et al. 2026]: Heterogeneity-based dynamic parameter sharing, which quantifies inter-agent heterogeneity and adaptively adjusts the sharing structure so that similar agents share more parameters while heterogeneous agents retain more specialized components\footnote{\url{ https://github.com/Harry67Hu/HetDPS}}.

    \item \textbf{HyperMARL}[Tessera et al. 2025]: Uses adaptive hypernetworks to generate or modulate agent-specific policy parameters, enabling agent specialization under a shared parameter-generation mechanism\footnote{\url{https://github.com/KaleabTessera/HyperMARL}}.
    \item \textbf{NoPS:} Each agent uses a separate, non-shared network, implemented in PyMARL by assigning each agent an independent copy of the default architecture.
\end{itemize}

\begin{table}[H]
\centering
\caption{Basic parameter-sharing baselines. All methods inherit the corresponding backbone settings unless otherwise specified.}
\label{tab:basic_ps_hyperparams}
\footnotesize
\setlength{\tabcolsep}{5pt}
\renewcommand{\arraystretch}{1.15}
\begin{tabularx}{\textwidth}{
    >{\raggedright\arraybackslash}p{0.16\textwidth}
    >{\raggedright\arraybackslash}p{0.22\textwidth}
    >{\raggedright\arraybackslash}X
}
\toprule
\textbf{Method} & \textbf{Backbones} & \textbf{Core hyperparameters} \\
\midrule
FuPS
& QMIX, QPLEX
& Full parameter sharing without agent identifiers; \texttt{obs\_agent\_id=False}. \\

FuPS+ID
& QMIX, QPLEX, MAPPO
& Full parameter sharing with one-hot agent identifiers; default PS setting. \\

NoPS
& QMIX, QPLEX
& Independent agent networks; implemented with \texttt{mac=independent}. \\

SePS
& QMIX, QPLEX
& Official selective-sharing defaults; no additional tuning beyond backbone settings. \\

GradPS
& QMIX, QPLEX, MAPPO
& Official value-based defaults. For MAPPO: cluster number 3, sharing period 20, reset probability 0, update interval 1. \\
\bottomrule
\end{tabularx}
\end{table}

\begin{table}[H]
\centering
\caption{Method-specific hyperparameters for adaptive or generated parameter sharing.}
\label{tab:adaptive_ps_hyperparams}
\footnotesize
\setlength{\tabcolsep}{5pt}
\renewcommand{\arraystretch}{1.18}
\begin{tabularx}{\textwidth}{
    >{\raggedright\arraybackslash}p{0.16\textwidth}
    >{\raggedright\arraybackslash}p{0.22\textwidth}
    >{\raggedright\arraybackslash}X
}
\toprule
\textbf{Method} & \textbf{Backbones} & \textbf{Core hyperparameters} \\
\midrule
AL-PCGrad
& QMIX, QPLEX, MAPPO
& Adaptive PCGrad over layer groups: FC, RNN, output. For QMIX/QPLEX, \texttt{top\_k}=1. \\

Kaleidoscope
& QMIX, QPLEX, MAPPO
& \textit{SMAC value-based:} deque length 100, diversity coefficient 5.0, reset interval 1M, reset ratio 0.2, sparsity weights $(1,2,4,8)$.
\par \textit{Predator-Prey:} diversity coefficient 0.5, reset interval 200K, reset ratio 0.1.
\par \textit{MAPPO:} 2 mask layers, diversity coefficient 0.1. \\

HyperMARL
& QMIX, QPLEX, MAPPO
& Embedding dimension 64, hypernetwork hidden dimension 64, initialization scale $\sqrt{2}$.
\par For value-based runs, \texttt{obs\_agent\_id=False}; for QPLEX, \texttt{weighted\_head=False}. \\

HetDPS
& QMIX, QPLEX, MAPPO
& \textit{Value-based:} update interval 50K, affinity clustering, threshold $-1.0$, CVAE latent dimension 8, learning rate $10^{-3}$, max samples 4096.
\par \textit{MAPPO:} update interval 20, VAE latent dimension 40, batch size 128, learning rate $5\times10^{-4}$, max samples 4096. \\
\bottomrule
\end{tabularx}
\end{table}

\paragraph{Gradient conflict operators.}

We further compare with representative gradient conflict handling methods. These methods are integrated into the same training pipeline by modifying only the gradient aggregation or update rule, while keeping the backbone architecture, loss functions, training schedule, and hyperparameters unchanged unless required by the original method.

\begin{itemize}
    \item \textbf{PCGrad}[Yu et al. 2020]: Projects conflicting task gradients onto the normal plane of each other to reduce destructive interference during joint optimization.
    \item \textbf{ConFIG}[Liu, Chu, and Thuerey 2025]: Constructs conflict-free update directions by reconciling gradients from different objectives, originally proposed for stabilizing multi-objective training in physics-informed neural networks.
    \item \textbf{CAGrad}[Liu et al. 2021]: Computes a conflict-averse update direction that balances average descent with worst-case task improvement, mitigating gradient conflicts in multi-task optimization.
    \item \textbf{FAMO}[Liu et al. 2023]: Performs fast adaptive multitask optimization by dynamically reweighting objectives with low computational overhead, improving the balance among tasks during training.
    \item \textbf{GCond}[Limarenko et al. 2026)]: Resolves gradient conflicts through accumulation-based stabilization, using historical gradient information to obtain more stable updates in large-scale multi-task learning.
\end{itemize}
\FloatBarrier

\subsection{Additional Experimental Results}\label{app:additional-results}

Tables~\ref{tab:qmix_based_SMAC}--\ref{tab:qmix_based_PP_median_iqr} summarize the performance of different PS methods. Tables~\ref{tab:qmix_based_SMAC} and~\ref{tab:qplex_based_SMAC} report the \textit{final test win rates} (with standard deviations) in SMAC with QMIX and QPLEX backbones, respectively. Table~\ref{tab:mappo_based_SMAC} reports the \textit{final test win rates} in SMAC with MAPPO. Table~\ref{tab:qmix_based_PP_median_iqr} presents the \textit{final test rewards} achieved in the Predator-Prey environment with QMIX, QPLEX, and MAPPO.

The \textbf{final test win rate} is defined as the \textit{maximum mean} win rate across evaluation checkpoints within the last 250k environment steps of training.

For statistical significance analysis, we perform one-sided paired Wilcoxon signed-rank tests for each backbone and benchmark. Within each task, we pair runs by position after sorting each method's run directories by name. Matching seed IDs have not been verified. For SMAC, we pool five pairs from each of six maps (i.e., $6\times5=30$ pairs). The null hypothesis assumes no performance difference between the compared methods, and improvements are considered statistically significant when $p<0.05$.

\begin{table}[H]
\caption{Final test win rate (\%) with standard deviation in SMAC with QMIX.
Symbol $^*$ indicates statistically significant improvement of AL-PCGrad over the strongest PS baseline (FuPS) according to the one-sided paired Wilcoxon signed-rank test ($p=4.61\times10^{-6}$).}
\label{tab:qmix_based_SMAC}
\centering
\scriptsize
\setlength{\tabcolsep}{2pt}
\begin{tabular*}{\linewidth}{@{\extracolsep{\fill}}l*{9}{c}@{}}
\toprule
Maps & AL-PCGrad & FuPS & FuPS+ID & NoPS & GradPS & Kaleidoscope & SePS & HyperMARL & HetDPS \\
\midrule
MMM2 & {\boldmath $90.0\,\pm\,2.5$} & $77.9\,\pm\,9.0$ & $80.1\,\pm\,9.7$ & $3.0\,\pm\,3.1$ & $64.4\,\pm\,3.8$ & $74.6\,\pm\,16.8$ & $0.0\,\pm\,0.0$ & $31.8\,\pm\,14.3$ & $31.6\,\pm\,23.7$ \\
MMM3 & {\boldmath $93.6\,\pm\,2.2$} & $92.0\,\pm\,1.7$ & $90.2\,\pm\,2.8$ & $14.0\,\pm\,9.6$ & $87.1\,\pm\,2.8$ & $81.1\,\pm\,0.0$ & $0.0\,\pm\,0.0$ & $28.8\,\pm\,7.1$ & $78.2\,\pm\,4.0$ \\
MMM4 & {\boldmath $89.6\,\pm\,4.6$} & $55.6\,\pm\,30.0$ & $57.5\,\pm\,22.5$ & $4.7\,\pm\,3.0$ & $77.2\,\pm\,5.4$ & $69.3\,\pm\,7.4$ & $0.0\,\pm\,0.0$ & $36.9\,\pm\,16.7$ & $60.9\,\pm\,11.5$ \\
3s5z\_vs\_3s6z & {\boldmath $43.8\,\pm\,18.1$} & $16.7\,\pm\,7.4$ & $12.2\,\pm\,7.5$ & $0.0\,\pm\,0.0$ & $26.5\,\pm\,3.3$ & $6.2\,\pm\,5.2$ & $0.0\,\pm\,0.0$ & $0.3\,\pm\,0.7$ & $4.7\,\pm\,3.1$ \\
5m\_vs\_6m & {\boldmath $71.4\,\pm\,5.9$} & $64.5\,\pm\,5.9$ & $66.0\,\pm\,5.6$ & $42.1\,\pm\,12.5$ & $58.9\,\pm\,5.5$ & $53.9\,\pm\,13.8$ & $59.0\,\pm\,3.0$ & $15.0\,\pm\,5.0$ & $52.4\,\pm\,3.9$ \\
27m\_vs\_30m & {\boldmath $57.5\,\pm\,9.7$} & $38.4\,\pm\,19.8$ & $37.3\,\pm\,4.9$ & $0.0\,\pm\,0.0$ & $29.4\,\pm\,8.1$ & $50.0\,\pm\,4.7$ & $0.0\,\pm\,0.0$ & $0.3\,\pm\,0.7$ & $5.9\,\pm\,6.2$ \\
\midrule Average & \textbf{74.3}$^{*}$ & 57.5 & 57.2 & 10.6 & 57.2 & 55.8 & 9.8 & 18.9 & 38.9 \\
\bottomrule
\end{tabular*}
\end{table}

\begin{table}[H]
\caption{Final test win rate (\%) with standard deviation in SMAC with QPLEX.
Symbol $^*$ indicates statistically significant improvement of AL-PCGrad over the strongest PS baseline (FuPS) according to the one-sided paired Wilcoxon signed-rank test ($p=5.53\times10^{-5}$).}
\label{tab:qplex_based_SMAC}
\centering
\scriptsize
\setlength{\tabcolsep}{2pt}
\begin{tabular*}{\linewidth}{@{\extracolsep{\fill}}l*{9}{c}@{}}
\toprule
Maps & AL-PCGrad & FuPS & FuPS+ID & NoPS & GradPS & Kaleidoscope & SePS & HyperMARL & HetDPS \\
\midrule
MMM2 & {\boldmath $83.1\,\pm\,7.7$} & $55.4\,\pm\,14.8$ & $53.2\,\pm\,16.7$ & $2.5\,\pm\,1.8$ & $52.0\,\pm\,19.2$ & $60.9\,\pm\,15.0$ & $0.0\,\pm\,0.0$ & $66.3\,\pm\,10.1$ & $51.3\,\pm\,19.4$ \\
MMM3 & {\boldmath $95.0\,\pm\,1.7$} & $93.5\,\pm\,1.3$ & $92.5\,\pm\,2.3$ & $27.0\,\pm\,13.5$ & $86.1\,\pm\,4.1$ & $81.3\,\pm\,9.7$ & $0.0\,\pm\,0.0$ & $80.9\,\pm\,7.2$ & $86.9\,\pm\,4.2$ \\
MMM4 & {\boldmath $90.0\,\pm\,3.8$} & $84.5\,\pm\,3.9$ & $85.9\,\pm\,2.7$ & $5.9\,\pm\,4.4$ & $72.8\,\pm\,13.4$ & $47.3\,\pm\,14.7$ & $0.0\,\pm\,0.0$ & $61.8\,\pm\,19.5$ & $70.6\,\pm\,5.8$ \\
3s5z\_vs\_3s6z & $64.3\,\pm\,6.4$ & $59.8\,\pm\,5.8$ & $63.4\,\pm\,6.0$ & $20.6\,\pm\,37.5$ & $53.6\,\pm\,8.2$ & $7.8\,\pm\,5.7$ & $0.0\,\pm\,0.0$ & $20.3\,\pm\,26.3$ & {\boldmath $69.7\,\pm\,4.5$} \\
5m\_vs\_6m & {\boldmath $79.7\,\pm\,3.0$} & $75.6\,\pm\,8.8$ & $72.7\,\pm\,4.1$ & $65.6\,\pm\,8.1$ & $54.0\,\pm\,4.5$ & $49.0\,\pm\,6.6$ & $56.2\,\pm\,0.0$ & $55.4\,\pm\,11.2$ & $59.3\,\pm\,9.8$ \\
27m\_vs\_30m & {\boldmath $81.9\,\pm\,6.4$} & $69.5\,\pm\,6.4$ & $66.1\,\pm\,4.8$ & $0.1\,\pm\,0.1$ & $29.6\,\pm\,10.2$ & $60.9\,\pm\,15.4$ & $0.0\,\pm\,0.0$ & $11.2\,\pm\,1.2$ & $24.9\,\pm\,8.3$ \\
\midrule Average & \textbf{82.3}$^*$ & 73.0 & 72.3 & 20.3 & 58.0 & 51.2 & 9.4 & 49.3 & 60.5 \\
\bottomrule
\end{tabular*}
\end{table}

\begin{table}[H]
\centering
\caption{Final test win rate (\%) with standard deviation in SMAC with MAPPO. Symbol $^*$ indicates statistically significant improvement of AL-PCGrad over the strongest PS baseline (FuPS+ID) according to the one-sided paired Wilcoxon signed-rank test ($p=5.12\times10^{-8}$).}
\label{tab:mappo_based_SMAC}
\scriptsize
\setlength{\tabcolsep}{2pt}
\begin{tabular*}{\linewidth}{@{\extracolsep{\fill}}l*{9}{c}@{}}
\toprule
Maps & AL-PCGrad & FuPS & FuPS+ID & NoPS & GradPS & Kaleidoscope & SePS & HyperMARL & HetDPS \\
\midrule
MMM2 & {\boldmath $48.9\,\pm\,11.8$} & $20.0\,\pm\,7.7$ & $3.2\,\pm\,1.8$ & $0.1\,\pm\,0.1$ & $20.7\,\pm\,9.4$ & $24.3\,\pm\,10.1$ & $10.0\,\pm\,20.0$ & $0.1\,\pm\,0.1$ & $31.7\,\pm\,20.3$ \\
MMM3 & {\boldmath $69.3\,\pm\,4.8$} & $55.7\,\pm\,25.6$ & $49.4\,\pm\,14.9$ & $0.1\,\pm\,0.1$ & $43.8\,\pm\,7.2$ & $37.5\,\pm\,4.1$ & $17.3\,\pm\,34.1$ & $3.2\,\pm\,5.5$ & $27.6\,\pm\,5.5$ \\
MMM4 & {\boldmath $47.6\,\pm\,13.1$} & $25.1\,\pm\,22.2$ & $14.9\,\pm\,8.1$ & $0.0\,\pm\,0.0$ & $28.4\,\pm\,9.3$ & $17.9\,\pm\,4.4$ & $0.1\,\pm\,0.1$ & $0.0\,\pm\,0.0$ & $6.4\,\pm\,9.3$ \\
3s5z\_vs\_3s6z & {\boldmath $71.4\,\pm\,3.7$} & $51.4\,\pm\,35.4$ & $64.4\,\pm\,4.2$ & $0.0\,\pm\,0.0$ & $57.5\,\pm\,4.4$ & $49.4\,\pm\,6.5$ & $0.0\,\pm\,0.0$ & $30.5\,\pm\,8.5$ & $42.1\,\pm\,3.2$ \\
5m\_vs\_6m & {\boldmath $59.8\,\pm\,5.5$} & $27.3\,\pm\,25.7$ & $41.7\,\pm\,3.9$ & $21.7\,\pm\,7.7$ & $35.3\,\pm\,9.3$ & $45.0\,\pm\,11.1$ & $27.8\,\pm\,12.1$ & $38.5\,\pm\,3.7$ & $30.8\,\pm\,9.3$ \\
27m\_vs\_30m & {\boldmath $67.5\,\pm\,5.4$} & $48.1\,\pm\,17.0$ & $55.3\,\pm\,4.6$ & $0.7\,\pm\,0.7$ & $0.0\,\pm\,0.0$ & $0.0\,\pm\,0.0$ & $0.3\,\pm\,0.2$ & $0.0\,\pm\,0.0$ & $0.0\,\pm\,0.0$ \\
\midrule
Average & \textbf{60.8}$^*$ & 37.9 & 38.1 & 3.8 & 31.0 & 29.0 & 9.2 & 12.1 & 23.1 \\
\bottomrule
\end{tabular*}
\end{table}

\noindent\begin{minipage}{\linewidth}
\paragraph{Predator-Prey returns.}
Table~\ref{tab:qmix_based_PP_median_iqr} compares final test returns on the Small and Large tasks using the protocol in Appendix~\ref{app:evaluation-protocols}.

\begin{table}[H]
\centering
\caption{Final test returns on Predator-Prey. Small and Large show the peak cross-run mean $\pm$ the cross-run population standard deviation at the same checkpoint. Avg. is the unweighted mean of the two task scores.}
\label{tab:qmix_based_PP_median_iqr}
\label{tab:rb-pp}
\scriptsize
\setlength{\tabcolsep}{2pt}
\begin{tabular*}{\linewidth}{@{\extracolsep{\fill}}lrrr rrr rrr@{}}
\toprule
 & \multicolumn{3}{c}{QMIX}
 & \multicolumn{3}{c}{QPLEX}
 & \multicolumn{3}{c}{MAPPO} \\
\cmidrule(lr){2-4}\cmidrule(lr){5-7}\cmidrule(l){8-10}
Method & Small & Large & Avg. & Small & Large & Avg. & Small & Large & Avg. \\
\midrule
AL-PCGrad
 & {\boldmath $107.5\,\pm\,0.2$} & {\boldmath $211.4\,\pm\,5.1$} & \textbf{159.43}
 & {\boldmath $73.4\,\pm\,2.6$} & {\boldmath $174.5\,\pm\,19.3$} & \textbf{123.96}
 & {\boldmath $76.8\,\pm\,1.6$} & {\boldmath $201.6\,\pm\,3.0$} & \textbf{139.19} \\
FuPS
 & $85.0\,\pm\,0.9$ & $188.5\,\pm\,10.0$ & 136.73
 & $69.3\,\pm\,1.4$ & $157.0\,\pm\,7.4$ & 113.17
 & $63.5\,\pm\,11.3$ & $189.4\,\pm\,23.6$ & 126.44 \\
FuPS+ID
 & $95.2\,\pm\,4.8$ & $173.5\,\pm\,47.0$ & 134.34
 & $66.5\,\pm\,6.6$ & $155.6\,\pm\,20.7$ & 111.02
 & $73.4\,\pm\,5.0$ & $190.6\,\pm\,13.6$ & 132.01 \\
NoPS
 & $96.1\,\pm\,2.3$ & $190.6\,\pm\,38.3$ & 143.34
 & $37.6\,\pm\,2.3$ & $88.5\,\pm\,7.8$ & 63.05
 & $34.1\,\pm\,4.6$ & $80.8\,\pm\,3.2$ & 57.45 \\
GradPS
 & $100.1\,\pm\,13.2$ & $204.5\,\pm\,12.3$ & 152.29
 & $60.4\,\pm\,3.7$ & $168.8\,\pm\,9.9$ & 114.60
 & $74.3\,\pm\,3.4$ & $187.1\,\pm\,24.5$ & 130.71 \\
Kaleidoscope
 & $45.6\,\pm\,5.7$ & $150.2\,\pm\,14.6$ & 97.87
 & $33.8\,\pm\,3.0$ & $91.3\,\pm\,7.1$ & 62.56
 & $74.6\,\pm\,2.2$ & $184.3\,\pm\,11.5$ & 129.42 \\
SePS
 & $25.4\,\pm\,31.1$ & $90.3\,\pm\,73.6$ & 57.85
 & $68.9\,\pm\,8.8$ & $152.0\,\pm\,14.5$ & 110.45
 & $44.5\,\pm\,8.2$ & $85.6\,\pm\,6.6$ & 65.06 \\
HyperMARL
 & $47.5\,\pm\,2.1$ & $97.8\,\pm\,15.1$ & 72.67
 & $35.5\,\pm\,1.3$ & $85.7\,\pm\,3.0$ & 60.57
 & $66.3\,\pm\,2.5$ & $171.7\,\pm\,11.2$ & 119.01 \\
HetDPS
 & $88.3\,\pm\,3.0$ & $210.5\,\pm\,5.3$ & 149.37
 & $63.8\,\pm\,7.2$ & $153.4\,\pm\,11.0$ & 108.63
 & $64.5\,\pm\,16.0$ & $180.1\,\pm\,8.6$ & 122.30 \\
\bottomrule
\end{tabular*}
\end{table}
\end{minipage}\par

\FloatBarrier

\subsection{Correlation between Layer Conflict and Final Win-Rate Gains Across Backbones}
\label{app:layer-conflict-gains}

\begin{figure}[H]
    \centering
    \reviewgraphic[width=.85\linewidth]{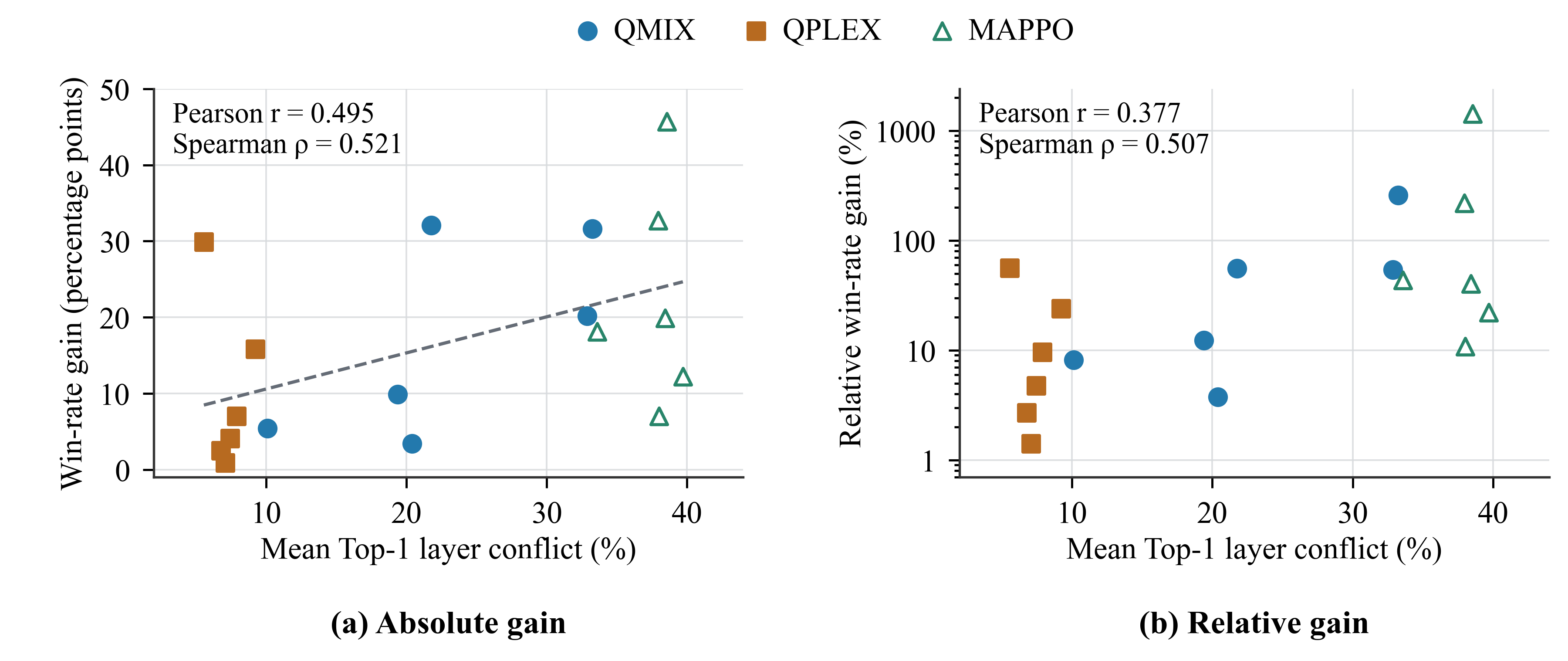}
    \captionsetup{labelformat=revisionnumber}
    \caption{Final win-rate gain of AL-PCGrad over FuPS+ID versus mean Top-1 layer conflict ratio for QMIX, QPLEX, and MAPPO on six SMAC maps. Panels show (a) absolute gain in percentage points and (b) gain as a percentage of the FuPS+ID win rate.}
    \label{fig:layer-conflict-gains}
\end{figure}

We ask whether AL-PCGrad yields larger gains over FuPS+ID when inter-agent gradient conflicts are more frequent. At each logged checkpoint (approximately every 10,000 environment steps), we take the highest layer conflict ratio. We average these values over checkpoints within each run and then across the five runs. Each point in Fig.~\ref{fig:layer-conflict-gains} pairs this mean Top-1 layer conflict ratio (x-axis) with AL-PCGrad's final win-rate gain over FuPS+ID (y-axis) for one backbone on one map. Panel~(a) reports the gain in percentage points and panel~(b) as a percentage of the FuPS+ID win rate.\par

\noindent Across the 18 backbone--map pairs, higher mean Top-1 layer conflict ratios tend to accompany larger absolute win-rate gains (Pearson $r=0.50$, Spearman $\rho=0.52$) and larger relative gains ($r=0.38$, $\rho=0.51$). Both Pearson correlations weaken after centering within each backbone, suggesting that differences among backbones contribute to the overall trend.\par

\clearpage

\subsection{Gradient Conflict and Actor-Loss Changes in MAPPO}
\label{app:conflict-outcomes}\label{app:uncorrected-actor-updates}
\begingroup\setlength{\intextsep}{2pt}\captionsetup{skip=2pt}

\noindent The main experiments measure team performance through win rates and returns. Here we examine how a single shared update affects individual MAPPO policy losses. The shared policy gradient is $g_s=\sum_{k=1}^{K}g_{s,k}$, where $g_{s,k}=\nabla_{\boldsymbol{\theta}_s}\mathcal{L}^{(k)}$ is agent $k$'s contribution. A small step along $-g_s$ can lower the overall loss while increasing agent $k$'s loss if $\langle g_{s,k},g_s\rangle<0$.\par

\noindent For each FuPS+ID actor update on six SMAC maps, we computed the fraction of agent pairs whose full-actor gradients had a negative inner product. Using the same minibatch and advantages before and after the update, we then counted the agents whose clipped policy loss increased. We correlated these two quantities across all updates on each map, including updates with zero conflict. Higher conflict ratios tended to accompany loss increases for more agents on all six maps (mean Pearson $r=0.173$, Fig.~\ref{fig:rb-actor-correlation}).\par

\begin{figure}[H]
    \centering
    \reviewgraphic[width=.75\linewidth]{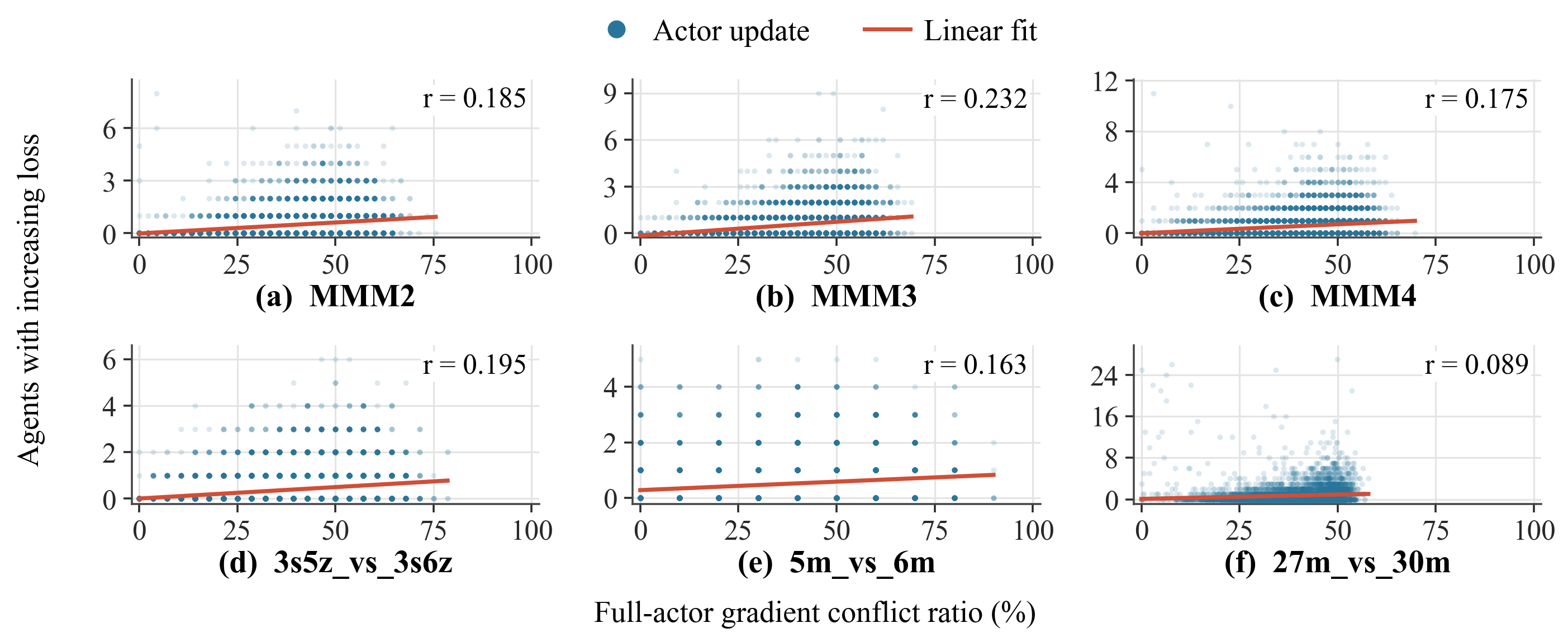}
    \captionsetup{labelformat=revisionnumber}
    \caption{Number of agents whose actor loss increases after an uncorrected MAPPO update versus the pre-update full-actor gradient conflict ratio on six SMAC maps.}
    \label{fig:rb-actor-correlation}
\end{figure}

\smallskip

\noindent To test whether gradient correction reduces these loss increases, we selected each minibatch with a positive conflict ratio in at least one layer during AL-PCGrad training. Starting from identical actor parameters and Adam states, we took two alternative steps using the same minibatch, advantages, and entropy gradient. Full-PS summed the original agent gradients. AL-PCGrad first applied PCGrad tensor by tensor in the layer with the highest conflict ratio. Training continued from the AL-PCGrad update.\par

\noindent For each branch, we compared each agent's clipped policy loss before and after the step. Each bar in Fig.~\ref{fig:rb-actor} gives the percentage of valid agent updates with a strict loss increase, pooled across the selected minibatches on one map. This percentage was lower with AL-PCGrad on all six maps. On \textit{MMM2}, it fell from 7.07\% to 5.97\%. The relative reduction from Full-PS averaged approximately 17\% across maps.\par

\begin{figure}[H]
    \centering
    \reviewgraphic[width=.75\linewidth]{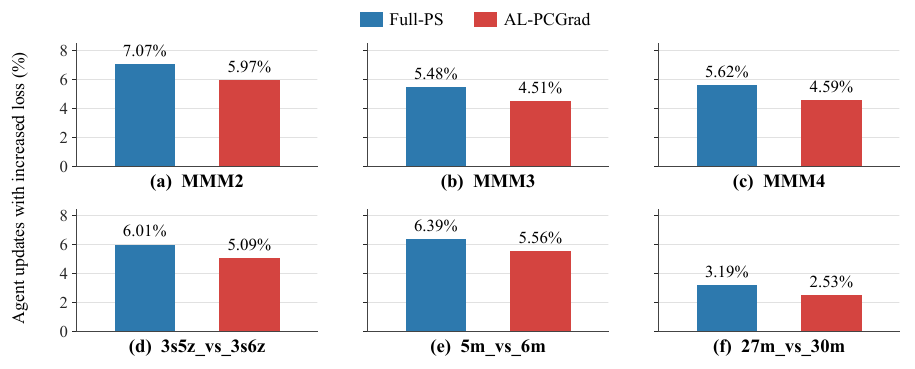}
    \captionsetup{labelformat=revisionnumber}
    \caption{Percentage of valid agent updates with increased actor loss under paired Full-PS and AL-PCGrad updates in MAPPO on six SMAC maps.}
    \label{fig:rb-actor}
\end{figure}

\endgroup
\FloatBarrier

\makeatletter\let\savedoverheadsecformat\@seccntformat\let\@seccntformat\reviewsecformat\makeatother\subsection{Analysis of Computational Overhead}\makeatletter\let\@seccntformat\savedoverheadsecformat\makeatother
\label{app:computational-overhead}

We analyze computational cost from two perspectives: parameter utilization and running time. Table~\ref{tab:qmix_based_params} reports the effective agent-side parameter count relative to FuPS+ID. Tables~\ref{tab:training_time_fps} and~\ref{tab:training_time_fps_mappo} report training time and FPS under QMIX and MAPPO, respectively. These results show that AL-PCGrad preserves the parameter efficiency of full parameter sharing while introducing only moderate training overhead.

\begin{table}[H]
\caption{
Effective agent-side parameter count (\%) in SMAC with QMIX, relative to FuPS+ID on each map.
}
\label{tab:qmix_based_params}
\centering
\scriptsize
\setlength{\tabcolsep}{3.5pt}
\renewcommand{\arraystretch}{1.05}
\begin{tabular*}{\linewidth}{@{\extracolsep{\fill}}lccccccc@{}}
\toprule
\textbf{Map} & \textbf{AL-PCGrad} & \textbf{FuPS+ID} & \textbf{NoPS} & \textbf{GradPS} & \textbf{Kaleidoscope} & \textbf{HyperMARL} & \textbf{HetDPS} \\
\midrule
MMM2 & \textbf{100.0} & \textbf{100.0} & 1000.0 & 231.5 & 673.6 & 1021.6 & 983.3 \\
MMM3 & \textbf{100.0} & \textbf{100.0} & 1100.0 & 238.8 & 741.5 & 1004.3 & 1080.6 \\
MMM4 & \textbf{100.0} & \textbf{100.0} & 1200.0 & 245.6 & 810.7 & 988.0 & 1177.6 \\
3s5z\_vs\_3s6z & \textbf{100.0} & \textbf{100.0} & 800.0 & 211.3 & 537.9 & 1066.4 & 789.0 \\
5m\_vs\_6m & \textbf{100.0} & \textbf{100.0} & 500.0 & 159.7 & 344.0 & 1207.5 & 494.6 \\
27m\_vs\_30m & \textbf{100.0} & \textbf{100.0} & 2700.0 & 276.2 & 1801.8 & 980.1 & 2606.2 \\
\textbf{Average} & \textbf{100.0} & \textbf{100.0} & 1216.7 & 227.2 & 818.3 & 1044.7 & 1188.5 \\
\bottomrule
\end{tabular*}
\end{table}

\textbf{Discussion.} The overhead of AL-PCGrad mainly comes from obtaining agent-wise gradients, and this cost depends on the backbone. With the optimized implementation, QMIX training on \textit{MMM2} (2M steps) increases from 3.71h to 4.76h, and the average time across six SMAC maps increases from 4.79h to 5.76h. For MAPPO, the overhead is smaller: on \textit{MMM2} (2M steps), the time increases from 2.38h to 2.57h, and the average time increases from 2.70h to 2.87h.

\begin{table}[H]
    \centering
    \caption{Training time (hours) and FPS of different PS methods with QMIX (higher FPS is better).}
    \label{tab:training_time_fps}
    \footnotesize
    \resizebox{\linewidth}{!}{
    \begin{tabular}{lccccccccc}
        \toprule
        \textbf{Map} & \textbf{FuPS+ID} & \textbf{AL-PCGrad} & \textbf{FuPS} & \textbf{NoPS} & \textbf{GradPS} & \textbf{Kaleidoscope} & \textbf{SePS} & \textbf{HyperMARL} & \textbf{HetDPS}\\
        \midrule
        MMM2 (2M)         & 3.71 (154) & 4.76 (117) & \textbf{3.68 (155)} & 9.03 (63) & 3.84 (148) & 5.75 (99) & 4.88 (117) & 4.41 (129) & 9.50 (60)\\
        MMM3 (2M)         & 3.84 (148) & 4.40 (126) & \textbf{3.81 (149)} & 10.10 (56) & 3.99 (143) & 5.79 (98) & 4.93 (115) & 4.78 (119) & 10.81 (53)\\
        MMM4 (2M)         & 4.21 (135) & 5.96 (93) & \textbf{3.83 (149)} & 10.88 (52) & 4.09 (139) & 5.96 (96) & 5.27 (108) & 4.26 (134) & 12.30 (46)\\
        3s5z\_vs\_3s6z (4M) & 6.88 (164) & 8.00 (139) & \textbf{6.80 (165)} & 13.90 (81) & 7.20 (156) & 11.37 (99) & 10.24 (109) & 7.07 (157) & 8.96 (124)\\
        5m\_vs\_6m (2M)   & 2.72 (209) & 3.17 (175) & \textbf{2.67 (213)} & 4.60 (124) & 2.85 (200) & 5.21 (109) & 3.91 (146) & 4.73 (120) & 5.97 (95)\\
        27m\_vs\_30m (2M) & 7.39 (77)  & 8.29 (67) & \textbf{6.24 (91)}  & 12.16 (47) &  7.29 (78) & 10.12 (56) & 9.13 (62) & 7.19 (79) & 31.61 (18)\\
        \textbf{Average} & 4.79 (147.8) & 5.76 (119.5) & \textbf{4.68 (151.5)} & 10.11 (70.5) & 4.70 (146.2) & 7.37 (92.8) & 6.39 (109.5) & 5.41 (123.0) & 13.19 (66.0)\\
        \bottomrule
    \end{tabular}
    }
\end{table}

\begin{table}[H]
    \centering
    \caption{Training time (hours) and FPS of different PS methods with MAPPO.}
    \label{tab:training_time_fps_mappo}
    \footnotesize
    \setlength{\tabcolsep}{4pt}
    \begin{tabular}{lcccccccc}
        \toprule
        \textbf{Map} & \textbf{FuPS+ID} & \textbf{AL-PCGrad} & \textbf{FuPS} & \textbf{NoPS} & \textbf{GradPS} & \textbf{Kaleidoscope} & \textbf{HyperMARL} & \textbf{HetDPS} \\
        \midrule
        MMM2 (2M)              & 2.38 (234) & 2.57 (216) & \textbf{2.34 (237)} & 4.92 (113) & 2.41 (231) & 2.66 (209) & 2.68 (208) & 2.67 (208)\\
        MMM3 (2M)              & 2.41 (231) & 2.79 (199) & \textbf{2.40 (231)} & 5.18 (107) & 2.44 (228) & 2.72 (205) & 2.82 (197) & 2.92 (190)\\
        MMM4 (2M)              & 2.53 (220) & 2.91 (191) & \textbf{2.51 (221)} & 8.54 (65)  & 2.64 (210) & 2.81 (197) & 3.16 (176) & 3.22 (172)\\
        3s5z\_vs\_3s6z (4M)    & 3.18 (349) & 3.05 (364) & \textbf{3.03 (367)} & 7.44 (149) & 3.63 (306) & 3.82 (291) & 2.96 (376) & 3.58 (311)\\
        5m\_vs\_6m (2M)        & 0.87 (639) & 0.88 (631) & \textbf{0.83 (671)} & 2.48 (224) & 0.97 (575) & 1.16 (480) & 0.83 (671) & 0.97 (575)\\
        27m\_vs\_30m (2M)      & 4.82 (115) & 5.03 (110) & \textbf{4.78 (116)} &16.85 (33)  & 3.17 (175) & 4.83 (115) & 3.56 (156) & 5.34 (104)\\
        Average                & 2.70 (298) & 2.87 (285) & \textbf{2.65 (307)} & 7.57 (115) & 2.54 (288) & 3.00 (250) & 2.67 (297) & 3.12 (260)\\
        \bottomrule
    \end{tabular}
\end{table}

\begin{figure}[H]
    \centering
    \reviewgraphic[width=0.66\linewidth]{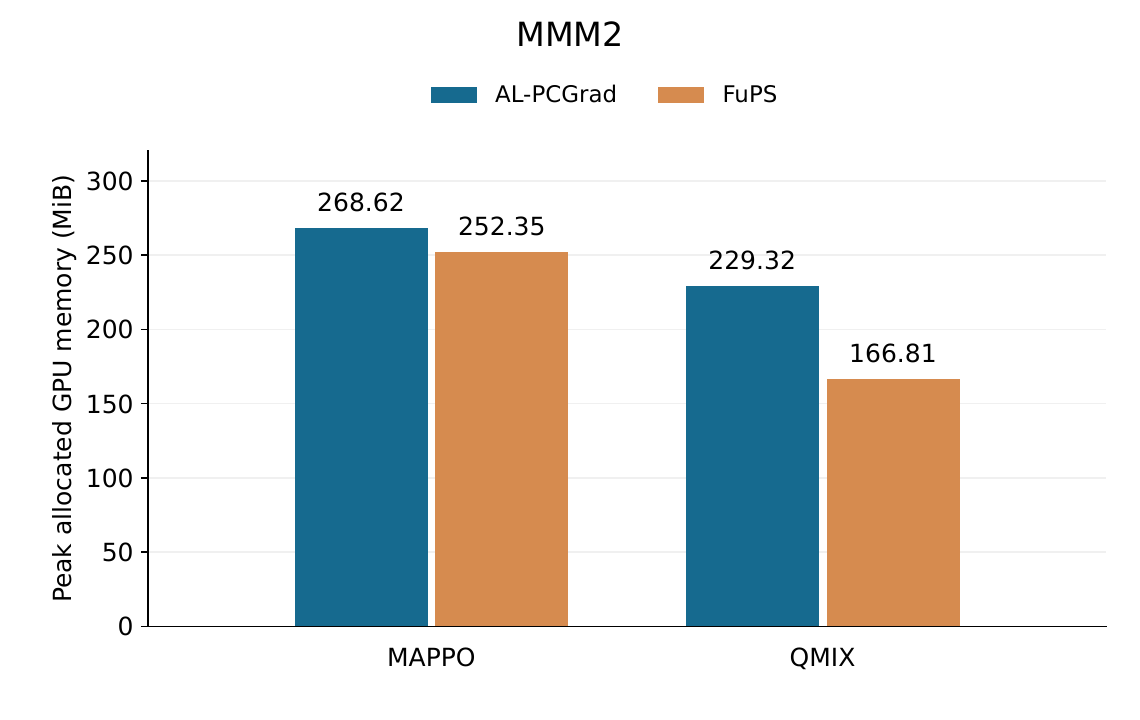}
    \captionsetup{labelformat=revisionnumber}
\caption{Peak GPU memory allocated on \textit{MMM2}.}
    \label{fig:peak-memory-mmm2}
\end{figure}

\paragraph{Peak GPU memory.}
We recorded the peak memory allocated by PyTorch during initialization, training, and evaluation. Figure~\ref{fig:peak-memory-mmm2} compares peak memory on \textit{MMM2} with MAPPO and QMIX. AL-PCGrad used 6.4\% more peak memory than FuPS on MAPPO and 37.5\% more on QMIX.

\FloatBarrier

\begingroup
\setlength{\intextsep}{3pt plus 1pt minus 1pt}
\subsubsection*{Agent Gradients from the Joint TD Loss in QMIX and QPLEX}
\label{app:alpcgrad-vd}

In QMIX and QPLEX, the mixer combines all agent utilities in the joint TD loss

\[
\mathcal{L}_{\mathrm{V}}(\boldsymbol{\theta})
=
\mathbb{E}\big[(y-Q_{\mathrm{tot}}(\boldsymbol{\tau},\mathbf{a};\boldsymbol{\theta}))^2\big],
\]

A backward pass through a single shared utility network returns their aggregate gradient $g_s$. To obtain each contribution, we evaluate the batch using $K$ utility-network copies with identical parameters $\boldsymbol{\theta}_k=\boldsymbol{\theta}_s$. The utilities and $Q_{\mathrm{tot}}$ are unchanged, while differentiation with respect to each copy yields $g_{s,k}=\nabla_{\boldsymbol{\theta}_k}\mathcal{L}_{\mathrm{V}}(\boldsymbol{\theta})$. We batch the forward computations, update the shared parameters with AL-PCGrad, and synchronize the copies after the update. The mixer uses its ordinary gradient. Figure~\ref{fig:alpcgrad_architecture}(a)--(b) illustrates this construction for QMIX. Algorithm~\ref{alg:qmix-agent-wise-grad} gives the procedure for both backbones.

\begin{figure}[H]
    \centering
    \includegraphics[width=0.90\linewidth]{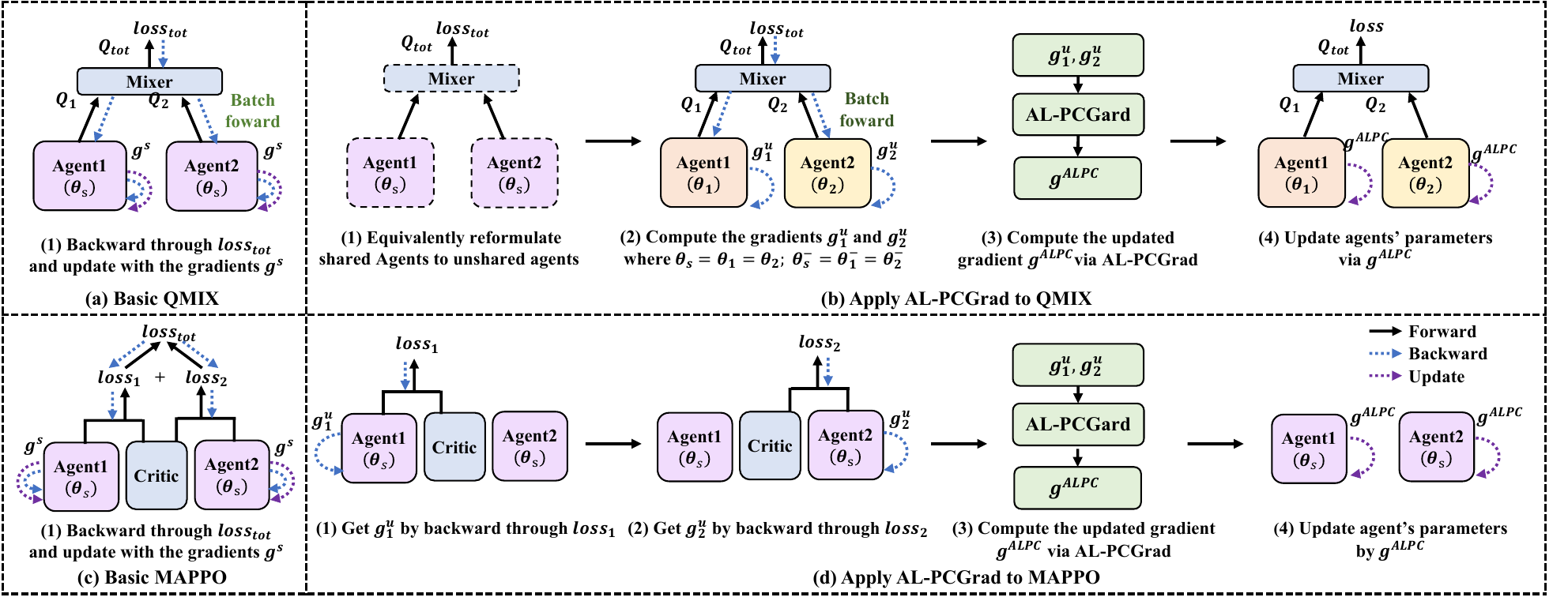}
\caption{
    Illustration of applying AL-PCGrad to QMIX and MAPPO.
    (a)--(b) In QMIX, the joint mixer loss provides only the shared gradient $g_s$, so we use an equivalent non-shared formulation to expose agent-wise gradients $g_{s,k}$.
    (c)--(d) In MAPPO, per-agent policy-gradient terms directly expose $g_{s,k}$ without changing the shared actor.
    }
    \label{fig:alpcgrad_architecture}
\end{figure}

\begin{algorithm}[H]
\caption{Obtaining Agent-Wise Gradients in QMIX/QPLEX}
\label{alg:qmix-agent-wise-grad}
\begin{algorithmic}[1]
\STATE \textbf{Input:} Shared utility-network parameters $\boldsymbol{\theta}_s$, batch $\mathcal{B}$, agent number $K$
\STATE Create synchronized utility-network copies $\{\boldsymbol{\theta}_k\}_{k=1}^{K}$ with $\boldsymbol{\theta}_1=\cdots=\boldsymbol{\theta}_K=\boldsymbol{\theta}_s$
\WHILE{training}
    \STATE Collect batch $\mathcal{B}$ and set $\boldsymbol{\theta}_k \leftarrow \boldsymbol{\theta}_s$ for all agents
    \STATE Compute utilities $Q_k(\tau_k,a_k;\boldsymbol{\theta}_k)$ and the joint value $Q_{\mathrm{tot}}(\boldsymbol{\tau},\mathbf{a})$
    \STATE Compute $\mathcal{L}_{\mathrm{V}}(\boldsymbol{\theta})=\mathbb{E}_{\mathcal{B}}\big[(y-Q_{\mathrm{tot}}(\boldsymbol{\tau},\mathbf{a};\boldsymbol{\theta}))^2\big]$
    \STATE Obtain agent-wise gradients $g_{s,k}=\nabla_{\boldsymbol{\theta}_k}\mathcal{L}_{\mathrm{V}}(\boldsymbol{\theta})$ for all $k$
    \STATE Compute $g_{s,AL}=\mathrm{AL\mbox{-}GCM}(\{g_{s,k}\}_{k=1}^{K})$
    \STATE Update the shared utility-network parameters with $g_{s,AL}$
    \STATE Synchronize all utility-network copies by setting $\boldsymbol{\theta}_k \leftarrow \boldsymbol{\theta}_s$
    \STATE Update the mixer with its standard gradient
\ENDWHILE
\end{algorithmic}
\end{algorithm}

\FloatBarrier
\subsubsection*{Agent Gradients from the Shared Actor in MAPPO}
\label{app:alpcgrad-pg}

MAPPO has a more direct implementation path. Its policy-gradient objective follows the main paper,

\[
\mathcal{L}_{\mathrm{P}}(\boldsymbol{\theta})
=
-\mathbb{E}\left[
\sum_{k=1}^{K}
\log \pi_k(a_k|\tau_k;\boldsymbol{\theta})A(\boldsymbol{\tau},\mathbf{a})
\right].
\]

The summation over agents is explicit, so each $g_{s,k}$ is obtained by differentiating the corresponding policy-gradient term with respect to the shared actor parameters $\boldsymbol{\theta}_s$. No actor duplication or forward change is needed, and the critic remains updated in the standard MAPPO way. This is why AL-PCGrad adds only a small cost to MAPPO.

\begin{algorithm}[H]
\caption{Obtaining Agent-Wise Gradients in MAPPO}
\label{alg:mappo-agent-wise-grad}
\begin{algorithmic}[1]
\STATE \textbf{Input:} Shared actor parameters $\boldsymbol{\theta}_s$, critic parameters $\boldsymbol{\psi}$, batch $\mathcal{B}$, agent number $K$
\WHILE{training}
    \STATE Collect rollout batch $\mathcal{B}$ and compute advantages with the centralized critic
    \FOR{each agent $k\in\{1,\ldots,K\}$}
        \STATE Extract the $k$-th term $\mathcal{L}^{(k)}$ from $\mathcal{L}_{\mathrm{P}}(\boldsymbol{\theta}_s)$:
        \newline\hspace{\algorithmicindent}$\mathcal{L}^{(k)}=-\mathbb{E}_{\mathcal{B}}\big[\log \pi_k(a_k|\tau_k;\boldsymbol{\theta}_s)\,A(\boldsymbol{\tau},\mathbf{a})\big]$
        \STATE Compute $g_{s,k}=\nabla_{\boldsymbol{\theta}_s}\mathcal{L}^{(k)}$
    \ENDFOR
    \STATE Compute $g_{s,AL}=\mathrm{AL\mbox{-}GCM}(\{g_{s,k}\}_{k=1}^{K})$
    \STATE Update the shared actor parameters $\boldsymbol{\theta}_s$ with $g_{s,AL}$
    \STATE Update the critic parameters $\boldsymbol{\psi}$ with the standard MAPPO critic loss
\ENDWHILE
\end{algorithmic}
\end{algorithm}

\FloatBarrier
\endgroup

\section{Extended Related Work}
\label{app:extended-related-work}

\subsection{Cooperative MARL}

Under centralized training with decentralized execution, value-decomposition methods link each agent's local action values to a team objective. VDN~\cite{sunehag2018value} sums the individual utilities, while QMIX~\cite{rashid2018qmix} learns a monotonic mixing function. QTRAN~\cite{son2019qtran} transforms the joint action-value function to preserve optimal actions under factorization. QPLEX~\cite{wang2021qplex} uses a duplex dueling architecture so that individually greedy actions form a greedy joint action. In QMIX and QPLEX, each agent's gradient contribution passes through its utility network from a single joint temporal-difference loss. In policy-gradient methods such as MAPPO~\cite{Yu2022mappo}, a centralized critic supplies advantage estimates, and each agent contributes a policy-loss term to the shared actor update. Opposing gradients in the VD case therefore indicate disagreement between contributions to the same team loss. Their effect on team performance is an empirical question.

\subsection{Parameter Sharing}

A shared policy can produce different behavior from the same local observation when it also receives an agent identifier~\cite{terry2020revisiting} or a learned role~\cite{wang2020roma}. CDS~\cite{cdsmarl2021} encourages specialization through a mutual-information objective that makes agents distinguishable from their trajectories. Other methods organize sharing by group. SePS~\cite{christianos2021scaling} trains one policy per cluster, AdaPS~\cite{aps2024} maps agent types to subnetworks, and HetDPS~\cite{hetdps} adjusts groups as its estimates of agent heterogeneity change.

Sharing can also vary within a network. Structured pruning~\cite{kim2023parameter} and learned masks~\cite{li2024kaleidoscope} select weights for individual agents. HyperMARL~\cite{hypermarl} uses a shared hypernetwork to generate agent-specific weights. Two agents can thus act with different weights while their gradients still update the same generator. Gradient conflict can guide these sharing decisions. GradPS~\cite{pmlr-v267-qin25c} clones neurons whose updates repeatedly cancel and groups agents with compatible gradients on each copy. HPS~\cite{fu2026hps} traces much of the conflict to changes in weight magnitude and shares weight directions while allowing agent-specific scales.

Layer selection also has a precedent in multi-task learning. Recon~\cite{shi2023recon} uses conflict scores accumulated during a search phase to turn selected layers into task-specific layers. AL-GCM-MARL keeps the shared architecture and selects a layer anew at each update. Within that layer it applies a correction operator such as PCGrad~\cite{yu2020gradient} separately to each parameter tensor. The remaining layers receive the usual sum of agent gradients.

PCGrad~\cite{yu2020gradient} addresses disagreement within an update by projecting a conflicting gradient onto the hyperplane orthogonal to another. The choice of where to apply this operation matters because a full-network inner product sums contributions from individual tensors. A positive contribution in one tensor can mask a negative contribution in another. AL-GCM-MARL ranks layers at each update by averaging the tensor-wise fractions of conflicting agent pairs. It applies the chosen operator separately to each tensor in the highest-ranked layer and aggregates gradients as usual elsewhere. The layer choice can change at the next update, and every agent continues to use the same weights.

\section{Future Work}
\label{app:future-work}

\subsection{Actor and Critic Updates}
Our MAPPO implementation applies AL-PCGrad to the shared actor with the advantages held fixed. The centralized critic learns from a separate value loss, and its estimates affect the advantages used in later actor updates. We will consider how to define agent-wise contributions to the critic's loss. This would let us test whether correcting both actor and critic gradients improves training stability and team return over actor-only correction.

\subsection{Severe Gradient Conflicts Across All Layers}

AL-GCM-MARL corrects the layer with the highest conflict ratio at each update. Our experiments have not separately examined updates in which severe conflicts occur across multiple layers or even all layers at once. We will study whether correcting a single layer is sufficient in such cases.

\subsection{Conflict Frequency and Magnitude}
Our layer-selection rule gives every negative inner product equal weight. A layer with many weak conflicts can therefore rank above one with fewer but stronger conflicts. We will compare our frequency score with a score that averages $\max\{0,-\langle g_{s,k}^{l,t},g_{s,j}^{l,t}\rangle\}$ over the same agent pairs and tensors. With one layer selected and the same correction operator in both cases, we will compare which layers the two scores select and how those choices affect team performance.

\subsection{Larger Teams, More Complex Agent Networks, and More Benchmarks and Baselines}\noindent \textit{Team size.} Our SMAC experiments cover teams of up to 27 agents. We will evaluate larger teams with the same agent network to study how team performance, training time, and peak memory change as the number of agents grows.\par\noindent\textit{Agent networks.} Our experiments use the default agent networks, which rely on fully connected and recurrent layers. At a fixed team size, we will evaluate more complex architectures, including deeper recurrent networks and Transformer-based policies.\par\noindent\textit{Benchmarks.} We evaluate AL-GCM-MARL on SMAC and Predator--Prey. We will extend this evaluation to SMACv2 to study how well the method handles a wider range of scenarios.\par\noindent\textit{Baselines.} Our evaluation covers eight baselines and three MARL backbones. We will consider additional baselines and backbones to assess how broadly the observed gains hold.

\end{document}